%% file: main.tex
\documentclass[10pt,twocolumn,letterpaper]{article}

\usepackage[pagenumbers]{cvpr}

\input{preamble}

\definecolor{cvprblue}{rgb}{0.21,0.49,0.74}
\usepackage[pagebackref,breaklinks,colorlinks,allcolors=cvprblue]{hyperref}

\title{EViL: Tomographic Error-Volume-in-the-Loop Densification for 3DGS\vspace{-6.2mm}} %

\author{
Florian Hahlbohm$^{1}$ \qquad Linus Franke$^{2}$ \qquad Lukas Radl$^{3}$ \qquad Darius Rückert$^{4}$\\Tim Weyrich$^{5, 6}$ \qquad Martin Eisemann$^{1}$ \qquad Marcus Magnor$^{1, 7}$\\
\small
$^1$TU Braunschweig \quad $^2$University of Würzburg \quad $^3$Graz University of Technology \quad $^4$Voxray\\[-2pt]
\small
$^5$FAU Erlangen-Nürnberg \quad $^6$University College London \quad $^7$University of New Mexico\\
\small\textbf{\url{https://fhahlbohm.github.io/evil}}
}

\begin{document}
\maketitle
\input{figures/0_teaser}
\input{sections/0_abstract}

\input{sections/1_introduction}
\input{sections/2_related_work}
\input{sections/3_method}
\input{sections/4_evaluation}
\input{sections/5_discussion}
\input{sections/6_conclusion}\par %
\input{sections/7_acks} %

{
    \small
    \bibliographystyle{ieeenat_fullname}
    \bibliography{main}
}

\appendix
\input{sections/X_suppl}

\end{document}

%% file: preamble.tex
\usepackage{microtype}
\usepackage[nott]{newtxtext} %
\usepackage{newtxmath}

\makeatletter
\renewcommand\paragraph{\@startsection{paragraph}{4}{\z@}%
  {5pt \@plus2pt \@minus2pt}%
  {-1em}%
  {\normalfont\normalsize\bfseries}}
\makeatother

\usepackage{soul}
\setuldepth{foobar}

\usepackage{nicefrac}
\usepackage{multicol, multirow}
\usepackage[table]{xcolor}
\definecolor{1st}{RGB}{102,194,164}
\definecolor{2nd}{RGB}{178,226,226}
\definecolor{3rd}{RGB}{217,248,241}
\definecolor{1stText}{RGB}{57,146,116}

\usepackage{dsfont}
\usepackage{enumitem}
\usepackage{bm}

\usepackage{cuted}

\usepackage{tikz}
\tikzset{
  ovlabel/.style={inner sep=1.5pt, font=\scriptsize,
                  text=white, fill=black, fill opacity=0.5, text opacity=1},
  ovpanel/.style={inner sep=0, outer sep=0, anchor=south west},
}

%% file: figures/0_teaser.tex
\begin{strip}
\centering
\vspace{-1.68cm} %
\includegraphics[width=1.0\linewidth]{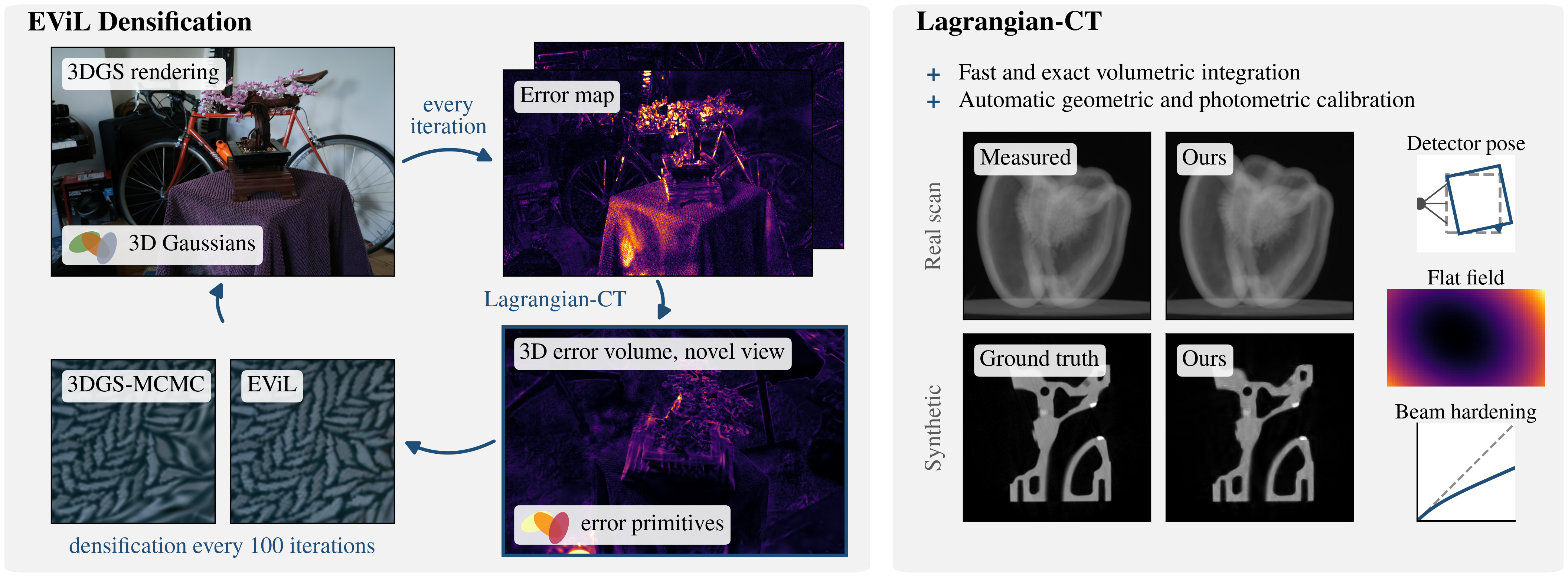}
\vspace{-5mm}
\captionsetup{type=figure}
\captionof{figure}{%
EViL keeps an \textbf{\ul{e}}rror \textbf{\ul{v}}olume \textbf{\ul{i}}n the \textbf{\ul{l}}oop of a 3D Gaussian Splatting~\cite{kerbl3Dgaussians} optimization. Left: the error map of each rendered view, \ie, its per-pixel training loss, serves as a projection of a 3D error density, which Lagrangian-CT reconstructs online. Densification then copies the Gaussians onto which the error volume projects the most error. Right: Lagrangian-CT integrates its primitives exactly along rays, calibrates the geometry and photometry of real scanners automatically, and reconstructs a volume within minutes. It reaches state-of-the-art quality on the real scans of NeAT~\cite{ruckert2022neat} (top, held-out projection) and the synthetic benchmark of R\textsuperscript{2}-Gaussian~\cite{zha2024r2gaussian} (bottom, volume slice).
}\label{fig:teaser}
\end{strip}

%% file: sections/0_abstract.tex
\begin{abstract}
Densification decides where the primitives of a radiance field are spent, yet 3D Gaussian Splatting (3DGS) still places them by heuristics on existing primitives.
Error maps show where a reconstruction is wrong, but not at what depth along the pixel rays.
Computed tomography (CT) resolves the same ambiguity for X-ray projections by reconstructing a volume from many views.
We introduce EViL, a densification method that follows this idea by maintaining a tomographically reconstructed 3D error volume in the loop.
The error volume is fitted to the per-pixel training loss of every iteration.
Gaussians are then densified according to the error the volume projects onto them and their positional gradients.
At equal primitive budgets, EViL improves over 3DGS-MCMC and per-pixel error-aware densification.
This in-the-loop reconstruction is enabled by Lagrangian-CT, a new cone-beam CT framework with exact ray integration of ellipsoidal primitives, a sorting-free tile-based differentiable renderer, and a physically-plausible detector model for real scanners.
Lagrangian-CT improves on the state of the art on synthetic sparse-view scans in about two minutes per volume.
On real scans, it outperforms NeAT by more than 1\,dB with sparse views at a quarter of its training time and matches it with limited angles.

\end{abstract}

%% file: sections/1_introduction.tex
\section{Introduction}
\label{sec:introduction}
Explicit primitive-based radiance fields such as 3D Gaussian Splatting (3DGS)~\cite{kerbl3Dgaussians} reconstruct a scene from posed images by optimizing a set of primitives with a differentiable rasterizer.
Since the structure-from-motion points used for initialization are typically too sparse, the set of primitives must grow during optimization.
The \emph{densification} strategy decides where the available primitives are spent and thus which parts of the scene are reconstructed well.
The adaptive density control of 3DGS clones and splits primitives with large screen-space positional gradients~\cite{kerbl3Dgaussians}, and 3DGS-MCMC~\cite{kheradmand243dgsmcmc} relocates low-opacity primitives to the positions of high-opacity ones.
Both criteria are heuristics on existing primitives and only loosely tied to where the reconstruction is wrong.
Recent work shows that a fixed primitive budget is spent better when the image error guides placement~\cite{hofer2026confidence, baranowski2026conegs}.
We instead reconstruct the image error as an explicit 3D volume in every optimization iteration and let it decide which Gaussians are densified (\cref{fig:teaser}).

The image error is the most direct evidence of where a reconstruction is wrong, but an error map is two-dimensional and leaves open where along its pixel rays the error lies.
Prior work resolves this ambiguity with an external depth estimate for the rays of a single view~\cite{baranowski2026conegs}, by triangulating error regions from two views~\cite{yang2025lpm, mai2026radmesh}, or by attributing the error to the primitives that rendered the pixels~\cite{hofer2026confidence, taming3dgs, rotabulo2025revising, ren2026fastgs}.
Computed tomography (CT) resolves the same ambiguity for X-ray projections by reconstructing a volume from many views.
Franke~\etal~\cite{franke2023vet} pioneered the transfer of this principle to rendering errors for completing point clouds, with the \emph{error volume} reconstructed in a separate stage by a neural tomography method~\cite{ruckert2022neat}.

We address two obstacles that stand between such an error volume and the densification of 3DGS.
First, an error map is not a true projection.
An X-ray accumulates attenuation along its entire path, whereas 3DGS, despite compositing its primitives like a volume, mostly reconstructs opaque surfaces, so the error of a pixel typically originates at the surface it sees.
Second, to be used \emph{in the loop}, \ie, in every iteration 
of a 3DGS optimization that takes only minutes~\cite{hahlbohm2026fastergs}, the tomographic reconstruction must be as fast as the rasterizer.

We present EViL, which keeps an \textbf{\ul{e}}rror \textbf{\ul{v}}olume \textbf{\ul{i}}n the \textbf{\ul{l}}oop of a 3DGS optimization by treating the per-pixel training loss of every iteration as its projection, at the cost of one additional rendering and backward pass (\cref{fig:teaser}, left).
Since an error map is not a true projection, a surface weighting concentrates the reconstructed error around the rendered surface.
Within a fixed budget, Gaussians that no longer contribute are relocated next to Gaussians selected by the error the volume projects onto them and by their positional gradient, replacing the opacity of 3DGS-MCMC~\cite{kheradmand243dgsmcmc} and the learned per-Gaussian confidence of Hofer~\etal~\cite{hofer2026confidence}.
As a separate model with its own capacity, the error volume adds no parameters to the Gaussians and leaves their training loss unchanged.
Reconstructed from all training views, it projects onto each Gaussian the error of every view that sees it.
At equal primitive budgets on Mip-NeRF~360 and Zip-NeRF, EViL clearly improves on 3DGS-MCMC and is ahead of or tied with the concurrent work of Hofer~\etal on every metric.
We thus see error volumes as a promising direction toward heuristics-free densification, in which a reconstruction of the error decides where primitives are needed.

For the second obstacle, Gaussian-based tomography methods come closest to the required speed, but none is both fast and exact, as the error volume during reconstruction requires.
Most CT approaches~\cite{cai2024xgaussian, zha2024r2gaussian, pieta2026factgs} use the local affine approximation of EWA splatting~\cite{zwicker2001ewasplat}, which treats the diverging rays through a primitive as parallel.
Closed-form integration along rays relies either on ray tracing~\cite{condor2025dontsplat, chen2026radioactive}, which is slower than rasterization, or on rasterizers~\cite{talegaonkar2025vol3dgs, wang2025xfield, yang2026exactgs} with approximate bounding, culling, and clipping.
We therefore propose Lagrangian-CT, to our knowledge the first Gaussian-based cone-beam CT framework whose renderer is fast and exact in all of these steps.

Named after the Lagrangian view of particle methods, Lagrangian-CT represents the volume with ellipsoidal primitives of constant, Epanechnikov, or truncated Gaussian density falloff and integrates each in closed form within its support.
Since optical depth is additive, a tailored tile-based rasterizer renders them without depth sorting.
Primitives are initialized inside the object's visual hull with backprojected densities, so unlike R\textsuperscript{2}-Gaussian~\cite{zha2024r2gaussian} and its successors, Lagrangian-CT requires no analytical reconstruction.
For robustness on real scans, which deviate from the ideal projection model, we extend the learned camera models of NeAT~\cite{ruckert2022neat} and PPISP~\cite{deutsch2026ppisp} to learn source intensity drift, flat-field offsets, beam hardening, and the detector pose jointly with the volume (\cref{fig:teaser}, right).
Beyond error volumes, Lagrangian-CT reconstructs a volume within minutes, improves on the state of the art on synthetic sparse-view scans, and on real scans outperforms NeAT with sparse views and matches it with limited angles.
We contribute:
\begin{itemize}
\item the tomographic reconstruction of a 3D error volume from the per-pixel training loss of 3DGS, with a surface weighting for mostly opaque scenes,
\item EViL, which reconstructs this error volume online, \ie, in the loop of the 3DGS optimization, and uses it as the error signal of a budgeted, relocation-based densification,
\item Lagrangian-CT, a cone-beam CT framework that integrates ellipsoidal primitives with three density falloffs exactly along rays in a tile-based differentiable renderer,
\item a physically-plausible detector model that calibrates the geometry and photometry of real scanners jointly with the volume, for state-of-the-art CT reconstruction.
\end{itemize}
The code of EViL and Lagrangian-CT is on our project page.

%% file: sections/2_related_work.tex
\section{Related Work}
\label{sec:related_work}

\paragraph{Tomographic Reconstruction}
Cone-beam CT recovers a volume of attenuation coefficients from X-ray projections.
Analytical methods such as FDK~\cite{feldkamp1984fdk} degrade quickly with sparse or limited-angle acquisitions, which iterative methods address with algebraic reconstruction~\cite{andersen1984sart} and regularization~\cite{sidky2008asdpocs}.
Following Neural Radiance Fields~\cite{mildenhall2020nerf}, neural methods represent the volume implicitly and optimize it by differentiable rendering~\cite{zang2021intratomo, zha2022naf, ruckert2022neat, cai2024saxnerf}.
Among primitive-based methods, X-Gaussian~\cite{cai2024xgaussian} renders view-independent Gaussians for X-ray view synthesis, R\textsuperscript{2}-Gaussian~\cite{zha2024r2gaussian} corrects the integration bias of splatting while keeping its affine approximation, FaCT-GS~\cite{pieta2026factgs} speeds up its kernels, and further variants add priors for very sparse views~\cite{lin2024difgaussian, li2025threedgrct}.
Vol3DGS~\cite{talegaonkar2025vol3dgs} and Exact-GS~\cite{yang2026exactgs} instead integrate untruncated Gaussians along rays in closed form, and X-Field~\cite{wang2025xfield} uses constant-density ellipsoids as EVER~\cite{mai2024ever} does for emissive media, but their rasterizers keep the screen-space bounds and culling of splatting and do not clip the integrals along rays.
Radioactive 3DGRT~\cite{chen2026radioactive} evaluates the closed form of the Gaussian with ray tracing, and Condor~\etal~\cite{condor2025dontsplat} ray trace compactly supported kernels for scattering and emissive media.
Lagrangian-CT integrates primitives of three compactly supported density falloffs in closed form and bounds, culls, and clips them exactly in a rasterizer, so every projection is that of a single consistent 3D density.
It also starts from a visual hull instead of an analytical reconstruction.

\paragraph{Calibration of Real Scans}
As real scans deviate from the ideal projection model, NeAT~\cite{ruckert2022neat} refines the projection geometry and learns a tone mapper jointly with its neural volume.
Thies~\etal~\cite{thies2025headmotion} compensate patient motion by gradient-based optimization with analytical derivatives of the backprojection, and Choi~\etal~\cite{choi2026pose} attribute the streak artifacts of splat-based CT to pose errors rather than to view sparsity and refine per-projection poses jointly with the Gaussians.
To reduce metal artifacts, splat-based methods further add a polychromatic forward model~\cite{choi2026polymar} and encode the energy-dependent attenuation of each Gaussian in a compact material parameter~\cite{choi2026compactmar}.
Lagrangian-CT calibrates the scanner rather than the materials, with one physically-plausible component each for a single rigid detector pose, source intensity drift, flat-field offsets, and beam hardening.

\paragraph{Densification in Gaussian Splatting}
The adaptive density control (ADC) of 3DGS~\cite{kerbl3Dgaussians} clones and splits Gaussians by their accumulated screen-space positional gradients.
Subsequent work revisits this criterion with absolute per-pixel gradients~\cite{ye2024absgs, yu2024gof}, pixel-aware weighting~\cite{zhang2024pixelgs,fang2025minisplatting,grubert2025improvedadc}, per-pixel error attribution~\cite{rotabulo2025revising}, error counts or importance aggregated over several views~\cite{ren2026fastgs, kim2025mhsampling}, edge or color cues~\cite{deng2025improvedgs, kim2024colorcued}, importance scores for a fixed budget~\cite{taming3dgs}, or the saddle-point structure of the loss~\cite{wang2025steepgs}.
EDGS~\cite{kotovenko2026edgs} reduces densification by triangulating dense matches for a better initialization.
Pruning removes Gaussians that contribute little, scored by their blending weights~\cite{niemeyer2024radsplat, fang2025minisplatting}, by the sensitivity of the loss to their parameters~\cite{hanson2025speedysplat}, or by multi-view consistency~\cite{ren2026fastgs}.
3DGS-MCMC~\cite{kheradmand243dgsmcmc} works at a fixed budget and relocates Gaussians to positions sampled from existing ones proportional to their opacity.
The concurrent work of Hofer~\etal~\cite{hofer2026confidence} keeps this budget but relocates Gaussians by their maximum blending weight and samples sources by absolute gradients and a learned per-Gaussian confidence.
EViL is closest to Hofer~\etal and adopts their relocation and color initialization, but takes its error signal from the error volume.

\paragraph{Lifting the Error to 3D}
Instead of scoring existing primitives, a second line of work estimates in 3D where primitives are needed.
LPM~\cite{yang2025lpm} intersects the viewing cones of matched high-error regions in pairs of views, and Radiance Meshes~\cite{mai2026radmesh} inserts a vertex where the rays through a tetrahedron from its two highest-error views approximately intersect.
ConeGS~\cite{baranowski2026conegs} inserts Gaussians along the viewing cones of high-error pixels at the depth of a pre-trained Instant-NGP~\cite{mueller2022instant} proxy, and the Augmented Radiance Field~\cite{yang2026augmented} fits supplementary Gaussians to the residual of each view after training and lifts them with the rendered depth.
Eulerian GS~\cite{polansky2026eulerian} samples Gaussians from a learned placement density whose gradient is estimated through the radiance field.
Closest to our work, VET~\cite{franke2023vet} reconstructs an error volume tomographically from the error images of a neural point-based renderer~\cite{ruckert2022adop} to complete its point cloud, running NeAT~\cite{ruckert2022neat} in a separate stage up to three times a scene.
EViL instead fits a primitive-based error volume jointly with the radiance field in every iteration, which the speed of Lagrangian-CT makes possible.
A surface weighting adapts the reconstruction to mostly opaque scenes, whose error maps are not true projections.
Unlike the placement density of Eulerian GS, the error volume is a tomographic reconstruction of the per-pixel loss itself and needs no gradient through the radiance field.
Unlike LPM and Radiance Meshes, it aggregates the error maps of all views instead of pairs, and unlike ConeGS, it needs no pre-trained proxy.

%% file: sections/3_method.tex
\section{Preliminaries}
\label{sec:preliminaries}
We recall the image formation of 3DGS and cone-beam CT, on which Lagrangian-CT (\cref{sec:lagrangianct}) and EViL (\cref{sec:evil}) build.

\paragraph{Gaussian Splatting}
3DGS~\cite{kerbl3Dgaussians} represents a scene with a set of anisotropic 3D Gaussians, each with a mean $\bm{\mu}$, a covariance $\bm{\Sigma}=\mathbf{R}\mathbf{S}\mathbf{S}^{\!\top}\mathbf{R}^{\!\top}$ parametrized by a rotation $\mathbf{R}$ and scales $\mathbf{S}=\operatorname{diag}(\mathbf{s})$, an opacity $o$, and a view-dependent color $\mathbf{c}$.
A tile-based rasterizer projects the Gaussians to the image plane~\cite{zwicker2001ewasplat} and alpha-composites them front to back,
\begin{align}\label{eq:alpha_blending}
\mathbf{C} &= \sum_{i=1}^{N} \alpha_i T_i \mathbf{c}_i, \quad T_i = \prod_{j=1}^{i-1}(1-\alpha_j),
\end{align}
where $\alpha_i$ is the opacity of the $i$\textsuperscript{th} of the $N$ depth-sorted Gaussians multiplied by its projected 2D Gaussian evaluated at the pixel, and $T_i$ is the transmittance in front of it.
The Gaussians are optimized by minimizing the loss
\begin{align}\label{eq:loss}
\mathcal{L} &= (1-\lambda)\,\mathcal{L}_1 + \lambda\,\mathcal{L}_\text{D-SSIM}
\end{align}
between rendered and training images, with $\lambda=0.2$.
During optimization, adaptive density control (ADC)~\cite{kerbl3Dgaussians} clones and splits Gaussians with large positional gradients and prunes those with low opacity.
3DGS-MCMC~\cite{kheradmand243dgsmcmc} instead bounds the number of Gaussians by a budget $N_{\max}$.
Gaussians whose opacity has fallen below a threshold are not pruned but relocated to the positions of Gaussians sampled proportional to their opacity, and the model grows by 5\% toward the budget in the same way.
Position noise and regularizers on opacity and scale keep the Gaussians exploring.

\paragraph{Cone-Beam CT}
An X-ray source and a flat detector rotate around an object, and each projection measures the intensity $I$ that reaches a detector pixel.
Following the Beer-Lambert law, the measured intensity relates to the attenuation coefficients $\rho(\mathbf{x})$ of the volume along the ray $\mathbf{r}(t)=\mathbf{o}+t\mathbf{d}$ from the source $\mathbf{o}$ to the pixel as
\begin{align}\label{eq:beer_lambert}
\tau(\mathbf{r}) &= -\log\frac{I}{I_0} = \int \rho(\mathbf{r}(t))\,\mathrm{d}t,
\end{align}
where $I_0$ is the intensity without any object and $\tau$ the \emph{optical depth} of the ray.
In a pinhole camera model, the source is the camera center and the detector the image plane, so a projection is an image of optical depths.
Unlike \cref{eq:alpha_blending}, \cref{eq:beer_lambert} is a sum of independent contributions, so the order in which primitives are processed does not matter.

\section{Lagrangian Cone-Beam CT}
\label{sec:lagrangianct}
\input{figures/1_pipeline}
Lagrangian-CT reconstructs the attenuation volume with ellipsoidal primitives by gradient descent on the difference between rendered and measured optical depths, and renders them exactly and fast enough for the loop of \cref{sec:evil}.

\subsection{Ellipsoidal Primitives}
\label{sec:ct_primitives}
\paragraph{Representation}
Each primitive $i$ has a mean $\bm{\mu}_i$, a rotation $\mathbf{R}_i$ stored as a quaternion, scales $\mathbf{s}_i$ stored as their logarithms, and a density $\sigma_i$ stored as its logarithm.
With the local coordinates $\mathbf{x}'=\mathbf{S}_i^{-1}\mathbf{R}_i^{\!\top}(\mathbf{x}-\bm{\mu}_i)$, its density is
\begin{equation}\label{eq:primitive_density}
\rho_i(\mathbf{x}) = \sigma_i\, f\!\left(\lVert\mathbf{x}'\rVert^2\right),
\end{equation}
where the \emph{density falloff} $f$ has compact support $\lVert\mathbf{x}'\rVert^2 \leq c$ (\cref{fig:primitives}), with constant density inside the ellipsoid as in EVER~\cite{mai2024ever}, an Epanechnikov kernel~\cite{condor2025dontsplat} with unit covariance, or a Gaussian of the same covariance truncated at $\nicefrac{1}{255}$ as in 3DGS.
Scales are the semi-axes of the ellipsoid for the constant falloff and standard deviations otherwise.

\paragraph{Exact Line Integrals}
Inserting \cref{eq:primitive_density} into \cref{eq:beer_lambert}, the optical depth of a ray is the sum of the line integrals through all primitives it intersects.
In local coordinates, the ray is $\mathbf{x}'(t)=\mathbf{o}'_i+t\mathbf{d}'_i$ with $\mathbf{d}'_i=\mathbf{S}_i^{-1}\mathbf{R}_i^{\!\top}\mathbf{d}$, and we parametrize it by the local arc length $s$ measured from its point closest to the origin, at squared distance $r^2$.
Since $\lVert\mathbf{x}'\rVert^2=r^2+s^2$, the ray leaves the support at $\pm h$ with $h=\sqrt{c-r^2}$, and the contribution of the primitive is
\begin{align}\label{eq:line_integral}
\tau_i(\mathbf{r}) = \frac{\sigma_i}{\lVert\mathbf{d}'_i\rVert}\, L(r^2), \quad L(r^2)&=\int_{-h}^{h} f(r^2+s^2)\,\mathrm{d}s,
\end{align}
where $L$ has a closed form for each falloff (\cref{fig:primitives}).
Note that the truncated Gaussian is integrated only inside its cutoff ellipsoid, so the rendered optical depth is the exact projection of a consistent 3D density, in contrast to the image-space truncation of 3DGS.
We also clip each ray to the depth range $[z_\mathrm{near}, z_\mathrm{far}]$ of the camera and, on the synthetic benchmark, to the bounding box of the reconstruction volume, so that no density is placed where the metric cannot see it.
The clipped arc lengths become the integration bounds of \cref{eq:line_integral}, and the segment integrals and their derivatives with respect to $r^2$ and both bounds are given in \cref{sec:suppl_lagrangianct}.

\paragraph{Rendering}
Lagrangian-CT renders with a tile-based rasterizer whose pipeline follows Faster-GS~\cite{hahlbohm2026fastergs} but, owing to the additivity of \cref{eq:beer_lambert}, requires no depth sorting.
Since optical depth accumulates without early termination, every emitted instance has to be processed, which makes the exact per-tile culling of StopThePop~\cite{radl2024stopthepop} more important than in alpha blending.
We test tiles against the exact silhouette ellipse of each cutoff ellipsoid, computed as in Gumhold~\cite{gumhold2003ellipsoids}.
Following Mip-Splatting~\cite{yu2024mip}, we dilate every primitive by the pixel footprint at its depth while preserving its total mass, and the same filter bounds the scales from below during optimization.
The rasterizer is described in full in \cref{sec:suppl_rendering}.

\subsection{Optimization}
\label{sec:ct_optimization}
We minimize the loss of \cref{eq:loss} between rendered and measured optical depths of a random training projection per iteration.
The D-SSIM term helps the early placement of primitives but blurs fine density variations later, so we disable it after densification.
To suppress streak artifacts in sparse-view settings, we add the 3D total variation regularizer of R\textsuperscript{2}-Gaussian~\cite{zha2024r2gaussian} on the density field, which we evaluate on a random $32^3$ voxel patch of a $256^3$ grid over the scene's bounding box. A CUDA kernel voxelizes the primitives into the patch and back-propagates through it.
Densification follows ADC~\cite{kerbl3Dgaussians}, with the densities of splits adjusted to preserve the optical depth through their centers.
Primitives are pruned by their \emph{opacity equivalent} $1-\exp(-\sigma_i \ell_i)$, with $\ell_i$ the line integral of $f$ along the largest axis, which makes the thresholds independent of the falloff.
Learning rates of the primitives decay exponentially by one order of magnitude over the 30k iterations (see \cref{sec:suppl_lagrangianct}).

\paragraph{Initialization}
We draw points from a scrambled Sobol sequence inside the bounding box and keep those inside the visual hull~\cite{laurentini1994visualhull}, \ie, points that project onto the object in every training view after an air-offset and noise threshold, until 50k survive.
Their densities are set to the unfiltered backprojection of the measurements, scaled so that the volume holds the measured mass times the overlap factor of 0.15 of R\textsuperscript{2}-Gaussian's FDK initialization~\cite{zha2024r2gaussian}.
Unlike R\textsuperscript{2}-Gaussian and 
its successors,
this requires no analytical reconstruction for initialization, and the visual hull places no mass in the air around the object.

\subsection{Physically-Plausible Detector Model}
\label{sec:ct_calibration}
\input{figures/2_beam_hardening}
Real scans deviate from \cref{eq:beer_lambert}: the source intensity drifts during the acquisition, the detector response varies across the sensor, the polychromatic spectrum causes beam hardening (\cref{fig:beam_hardening}), and the detector pose differs from the nominal geometry.
Where NeAT~\cite{ruckert2022neat} absorbs some of these effects with a learned tone mapper, we adapt PPISP~\cite{deutsch2026ppisp} to the attenuation domain, since its physically-plausible components model one effect each and thus cannot absorb the attenuation of the object.
Our model maps the rendered optical depth $\tau$ of a pixel $(u,v)$ in projection $k$ to the measured one as
\begin{equation}\label{eq:ct_ppisp}
\hat{\tau} = g(\tau) + b_k + q(u,v),
\end{equation}
where $b_k$ is a per-projection offset modeling the source intensity, $q$ a quadratic flat-field offset over the detector without constant term, and $g(\tau)=-\log\sum_m w_m e^{-a_m\tau}$ a monotone, concave beam-hardening response with softmax weights $w_m$ and attenuations $a_m$ normalized such that $g'(0)=1$, which keeps the density scale calibrated.
These parameters are optimized jointly with the volume and initialized close to the identity, and the offsets of test projections are interpolated from the neighboring training projections in acquisition order, since the drift is temporal.

\paragraph{Detector Pose Correction}
Instead of refining a pose per projection~\cite{choi2026pose}, we model geometric deviations as a single rigid 6-DoF correction of the detector pose in camera space, which is applied to the view transform before rendering, initialized to the identity, and optimized jointly with the volume.
Its gradient is reduced from the per-primitive gradients in the preprocess backward kernel.
\looseness=-1 %
Both the photometric and the geometric calibration are fused into the renderer's CUDA kernels at little measurable cost (see \cref{sec:suppl_lagrangianct}).

\section{Error Volumes in the Loop}
\label{sec:evil}

EViL optimizes two models concurrently: the 3DGS model and an \emph{error volume}, a Lagrangian-CT model with the truncated Gaussian falloff that is fitted to the per-pixel errors of the 3DGS model in the training views (\cref{fig:teaser}).
In every iteration, the rendered image is compared with its training image, and the resulting error map updates the error volume (\cref{sec:error_volume}).
Both models are densified in the same steps, the error volume by a relocation scheme of its own and the 3DGS model by the error volume (\cref{sec:error_densification}).

\subsection{Error Volume}
\label{sec:error_volume}
Let $\mathbf{I}$ be the rendered and $\mathbf{I}^\ast$ the training image of the current view.
We define the error map $e$ as the detached per-pixel training loss,
\begin{equation}\label{eq:error_map}
e = (1-\lambda)\,\lvert \mathbf{I}-\mathbf{I}^\ast\rvert + \lambda\left(1-\operatorname{SSIM}(\mathbf{I},\mathbf{I}^\ast)\right),
\end{equation}
evaluated per pixel and averaged over the color channels, with $\lambda$ as in \cref{eq:loss}, so that the error map costs nothing beyond the per-pixel maps the loss computes anyway.
We interpret $e$ as the optical depth of an unknown 3D error density along the pixel rays, \ie, as a noisy projection of the error volume.
The error volume is fitted to it by minimizing
\begin{equation}\label{eq:error_volume_loss}
\mathcal{L}_\text{EV} = \frac{1}{\lvert\mathcal{P}\rvert}\sum_{\mathbf{p}\in\mathcal{P}} \bigl[\left(\tau_e(\mathbf{p})-e(\mathbf{p})\right)^2 + \lambda_\text{mass}\,\tau_e(\mathbf{p})\bigr] %
\end{equation}
over the pixels $\mathcal{P}$ of the view, where $\tau_e$ is the rendered optical depth of the error volume and the second term with $\lambda_\text{mass}=0.01$ regularizes its mass.
This corresponds to a least-squares tomographic reconstruction from all training views with a sparsity prior.
The error volume is updated once per iteration with the same view as the 3DGS model, so its reconstruction interleaves with the optimization it diagnoses.

\paragraph{Surface Weighting}
A pixel's error is caused by the surface the pixel sees, not by the empty space in front of it.
We therefore let the rasterizer output the expected depth $E$, the depth variance $V$, and the final transmittance \mbox{$T=T_{N+1}$} of the 3DGS model per pixel and weight the contribution of each error primitive to a ray by
\begin{equation}\label{eq:surface_weight}
w = (1 - T)\sqrt{\frac{V_\beta}{\sigma_z^2 + V_\beta}}\,\exp\!\left(-\frac{(z^\ast - E)^2}{2\left(\sigma_z^2 + V_\beta\right)}\right) + T, %
\end{equation}
where $V_\beta = V + (\beta E)^2$, $z^\ast$ is the depth of the error primitive's point closest to the ray, $\sigma_z$ its standard deviation along the ray, and $\beta=0.02$ a relative depth band.
Where the 3DGS model is opaque and confident, error mass is attributed near its surface. Where it is transparent or uncertain, the weighting relaxes and error mass may lie anywhere along the ray.

\paragraph{Error-Volume Optimization}
The error volume starts from the same sparse points as the 3DGS model, with its own budget of 1M error primitives.
It is densified in the same steps as the 3DGS model by a relocation scheme of its own, relocating the error primitives that explained the least error to copies of those with the largest mean positional gradient.
Its scales are bounded below by the 3D filter of Lagrangian-CT and above by 3\% of the camera extent, as larger primitives smear the error along the rays of under-observed regions.
As the error volume only serves the densification of the 3DGS model, we omit position noise and regularizers and stop updating it once that densification ends.

\subsection{Error-Driven Densification}
\label{sec:error_densification}

The 3DGS model is densified in the relocation framework of 3DGS-MCMC~\cite{kheradmand243dgsmcmc} with a fixed budget~$N_\mathrm{max}$.
3DGS primitives that no longer contribute are relocated, and the model grows toward the budget.
Both operations copy existing primitives (the \emph{sources}), which EViL selects with the error volume.

\paragraph{Error Score}
For every 3DGS primitive $i$, we accumulate the optical depth of the error volume at the pixels it contributed to, weighted by its blending weight,
\begin{equation}
    \varepsilon_i = \sum_{v\in\mathcal{V}}\,\sum_{\mathbf{p}\in\mathcal{P}_v} \alpha_i(\mathbf{p})\,T_i(\mathbf{p})\,\tau_e(\mathbf{p}),
    \label{eq:error_score}
\end{equation}
where $\mathcal{V}$ are the views rendered since the last densification step and $\mathcal{P}_v$ the pixels of view $v$.
The error score $\varepsilon_i$ is thus the projection of the error volume onto the footprint of the primitive, and the backward pass of the 3DGS rasterizer accumulates it alongside the gradients.

\paragraph{Source Selection}
We sample 80\% of the sources with probability
\begin{equation}
    P(i) \propto \operatorname{rank}(g_i) \cdot \bigl((1-\gamma) + \gamma\,(0.2 + \operatorname{rank}(\varepsilon_i))\bigr), %
    \label{eq:source_sampling}
\end{equation}
where $g_i$ is the absolute positional gradient~\cite{ye2024absgs}, both ranks are normalized to $[0,1]$, and $\gamma$ is faded in from 0 to 1 over the first 5k iterations, in which the error volume is still coarse.
The remaining 20\% are sampled proportional to $\varepsilon_i$ itself.
The copies draw their positions from the source with the scale and opacity adjustment of 3DGS-MCMC.

\paragraph{Schedule}
Every 100 iterations from iteration 600 to 24900, the model grows by 5\% toward $N_\mathrm{max}$, and every fourth step additionally relocates the primitives with the lowest \emph{impact}, their largest effect on the color of any pixel since the last relocation.
Relocated primitives take the color of the pixel they project to in the next training view that sees them (\cf~\cite{hofer2026confidence}).
After densification has ended (iteration 25k), we anneal the Adam steps of all Gaussian parameters but the means by the cosine factor $\phi + (1-\phi)\,\tfrac{1}{2}\bigl(1+\cos(\pi t)\bigr)$, where $t\in[0,1]$ is the progress through this phase and $\phi=0.1$, and use the exponential moving average of all Gaussian parameters over this phase (decay 0.999) as the final model. %

\paragraph{Loss}
EViL trains the 3DGS model with the plain loss of \cref{eq:loss}, the opacity and scale regularizers of 3DGS-MCMC while densifying, and no position noise.
The error signal comes entirely from the error volume, which aggregates the loss of all views in 3D and is a separate model.
The 3DGS model therefore keeps its standard parametrization and color loss.
In contrast, Hofer~\etal learn a confidence per primitive and weight the color loss with it.

%% file: figures/1_pipeline.tex
\begin{figure}[t]
\centering
\includegraphics[width=\linewidth]{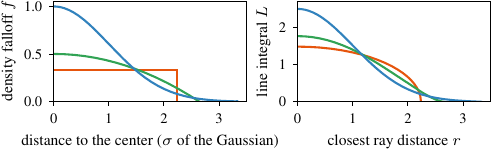}\\[2pt]
\scriptsize
\setlength\tabcolsep{0pt}
\begin{tabular*}{\linewidth}{@{\extracolsep{\fill}}lccc@{}}
\toprule
Falloff & $f\!\left(\lVert\mathbf{x}'\rVert^2\right)$ & $c$ & $L(r^2)$ \\
\midrule
\textcolor[HTML]{E6550D}{\rule[0.5ex]{1.2em}{1pt}}~Constant     & $1$ & $1$ & $2h$ \\
\textcolor[HTML]{31A354}{\rule[0.5ex]{1.2em}{1pt}}~Epanechnikov & $1-\lVert\mathbf{x}'\rVert^2/7$ & $7$ & $4h^3/(3c)$ \\
\textcolor[HTML]{3182BD}{\rule[0.5ex]{1.2em}{1pt}}~Gaussian     & $\exp\!\left(-\lVert\mathbf{x}'\rVert^2/2\right)$ & $2\ln 255$ & $\sqrt{2\pi}\,e^{-r^2/2}\operatorname{erf}\!\left(h/\sqrt{2}\right)$ \\
\bottomrule
\end{tabular*}
\caption{%
Lagrangian-CT primitives of equal covariance and total mass. Top: density falloffs $f$ (\cref{eq:primitive_density}, left) and their exact line integrals $L$ over the closest distance $r$ between ray and center (\cref{eq:line_integral}, right). The Gaussian concentrates the most optical depth at the center, the constant falloff the least. Bottom: definitions with support cutoff $c$ and $h=\sqrt{c-r^2}$.
}\label{fig:primitives}
\end{figure}

%% file: figures/2_beam_hardening.tex
\begin{figure}[t]
\centering
\includegraphics[width=\linewidth]{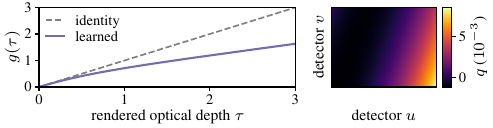}
\caption{%
Detector model (\cref{eq:ct_ppisp}) learned on the \emph{pepper} scan of NeAT~\cite{ruckert2022neat}. Left: the beam hardening response $g$ from rendered to measured optical depth. Its unit slope at $\tau=0$ keeps the density scale calibrated, and it falls below the identity for strongly attenuating rays. Right: the flat-field offset $q$.
}\label{fig:beam_hardening}
\end{figure}

%% file: sections/4_evaluation.tex
\section{Evaluation}
\label{sec:evaluation}
\input{figures/3_comparison}
We evaluate Lagrangian-CT on synthetic and real data (\cref{sec:eval_ct}) and EViL on Mip-NeRF~360 and Zip-NeRF (\cref{sec:eval_evil}).
We ran all CT methods on one RTX~4090 and all EViL experiments on one RTX~5090.

\subsection{Cone-Beam CT Reconstruction}
\label{sec:eval_ct}
\input{tables/1_ct_synthetic}
\paragraph{Synthetic Data}
We follow the protocol of R\textsuperscript{2}-Gaussian~\cite{zha2024r2gaussian}: 15 synthetic volumes at $256^3$ voxels from medical, biological, and synthetic sources, projected with TIGRE~\cite{biguri2016tigre} to $512^2$ cone-beam projections with detector and photon noise, of which 25 or 50 views spanning $360^\circ$ are used for reconstruction.\footnote{The released projections carry two artifacts of their generator, a voxel-selection error of TIGRE's Siddon projector and one-ray-per-pixel stripes. Lagrangian-CT reconstructs these patterns, which likely costs capacity, but we keep the data unchanged for comparability.}
Quality is measured on the reconstructed volume as 3D PSNR and the mean SSIM over its 2D slices, using the metric code of R\textsuperscript{2}-Gaussian.
\cref{tab:ct_synthetic} compares Lagrangian-CT with the three density falloffs against NeAT~\cite{ruckert2022neat} and the Gaussian-based methods R\textsuperscript{2}-Gaussian, Vol3DGS~\cite{talegaonkar2025vol3dgs}, Exact-GS~\cite{yang2026exactgs}, and FaCT-GS~\cite{pieta2026factgs}, all run with their published configurations.
NeAT runs with its tone mapper and pose refinement disabled, since the synthetic geometry is exact.
With the truncated Gaussian falloff, Lagrangian-CT is clearly above the best baseline, Exact-GS, in PSNR at both view counts and in SSIM at 25 views, and on par in SSIM at 50 views. Among the baselines, the exact integration of Vol3DGS and Exact-GS brings no advantage over the splatting approximation of R\textsuperscript{2}-Gaussian on this benchmark, FaCT-GS trails it slightly, and NeAT clearly.
Lagrangian-CT trains within minutes, several times faster than R\textsuperscript{2}-Gaussian and Vol3DGS and about an order of magnitude faster than Exact-GS and NeAT. Only FaCT-GS is faster, at clearly lower quality.
\cref{fig:teaser} shows reconstructed slices next to the ground truth, \cref{fig:comparison} compares a slice with the baselines, and more slices are shown in \cref{fig:ct_comparison_synthetic,fig:ct_comparison_real}.
The Epanechnikov falloff trails the Gaussian falloff by less than half a decibel with 30\% fewer primitives, whereas the constant falloff trails by more than two decibels with less than half of them: the discontinuous density at the ellipsoid boundary is a poor model for the smooth density transitions of real objects, and its silhouette gradients are ill-conditioned.
Component ablations, in particular of the 3D total variation regularizer, which accounts for most of the gain at 25 views, are in \cref{sec:suppl_ct_ablation}.

\input{tables/2_ct_real}
\paragraph{Real Data}
We further evaluate on the six real cone-beam scans of NeAT~\cite{ruckert2022neat}, with 360 to 3000 projections each from a Nikon scanner, in its sparse-view (25 uniformly spaced projections) and limited-angle ($80^\circ$ arc) settings with NeAT's exact splits.
As no ground-truth volumes exist, quality is measured on the held-out projections, with NeAT's masks excluding invalid pixels.
NeAT uses its own self-calibration, and the Gaussian-based methods run with the nominal geometry, which is all their pipelines support, and with our pose correction added, so that the remaining gap isolates the photometric model.
In the sparse-view setting (\cref{tab:ct_real}, \cref{fig:comparison}), Lagrangian-CT with the full detector model clearly outperforms NeAT at a quarter of its training time.
The calibration is what makes the difference: on the raw data, Lagrangian-CT matches R\textsuperscript{2}-Gaussian, the pose correction helps both slightly, and the photometric model accounts for the bulk of the gain.
In the limited-angle setting, Lagrangian-CT and NeAT are tied. 
Without the photometric model, the pose correction hurts every method here, although the data contain the same detector misalignment as in the sparse-view setting: the $80^\circ$ arc leaves the pose poorly constrained, so the correction absorbs reconstruction error instead.

\subsection{Error-Volume-Driven Densification}
\label{sec:eval_evil}
\input{tables/3_benchmark}
\paragraph{Setup}
We evaluate on the nine scenes of Mip-NeRF~360~\cite{barron2022mipnerf360} at the image resolutions and train$\slash$test split of 3DGS~\cite{kerbl3Dgaussians} and on the four scenes of Zip-NeRF~\cite{barron2023ICCV} at half resolution, with 30k iterations each.
Following the fixed-budget protocol of 3DGS-MCMC~\cite{kheradmand243dgsmcmc}, we use the scene-specific primitive budgets of Liu~\etal~\cite{liu2025betasplatting} and 2M on Zip-NeRF, the same Faster-GS~\cite{hahlbohm2026fastergs} implementation with spherical harmonics, the anti-aliasing filters of Mip-Splatting~\cite{yu2024mip}, and PPISP~\cite{deutsch2026ppisp}.
Our baselines are the adaptive density control of 3DGS, which is not bound to a budget, 3DGS-MCMC, and ConeGS~\cite{baranowski2026conegs}, whose official release we equip with the Faster-GS rasterizer, optimizer, anti-aliasing filter, and PPISP.
We re-implement the concurrent confidence-aware densification of Hofer~\etal~\cite{hofer2026confidence} due to the absence of source code with the same relocation and growth schedule of EViL, so that only the error signals differ (\cref{sec:evil}) and the confidence-weighted loss they require.
To study where the methods differ, we follow Hofer~\etal~\cite{hofer2026confidence} and split every test image into a foreground and a background region by the farthest 25\% of pixels of aligned Depth Anything V2~\cite{yang2024depthanythingv2} depth (see \cref{sec:suppl_fgbg}).

\paragraph{Results}
On Mip-NeRF~360 (\cref{tab:benchmark}), the three relocation-based schemes arrive at similar quality and all improve on 3DGS and ConeGS. EViL leads the confidence-aware densification and 3DGS-MCMC, with the gains over 3DGS-MCMC indoors and in the background, where opacity-driven relocation is weakest, while the two are on par outdoors.
On Zip-NeRF, 3DGS-MCMC runs out of memory with its default opacity regularization: most of its Gaussians fall below the relocation threshold and are relocated onto the few remaining ones, and the copies of large Gaussians close to the cameras cover large parts of the image. We therefore lower the weight to 0.001 for the three relocation-based schemes, which also improves the other two. EViL and the confidence-aware densification then have significant leads over 3DGS-MCMC and 3DGS. EViL is the best in SSIM and LPIPS, while its PSNR is similar to both ConeGS and the confidence-aware densification.
\cref{fig:comparison} shows crops of test views, and more are shown in \cref{fig:qualitative}.

%% file: figures/3_comparison.tex
\begin{figure*}[t]
\centering
\includegraphics[width=\linewidth]{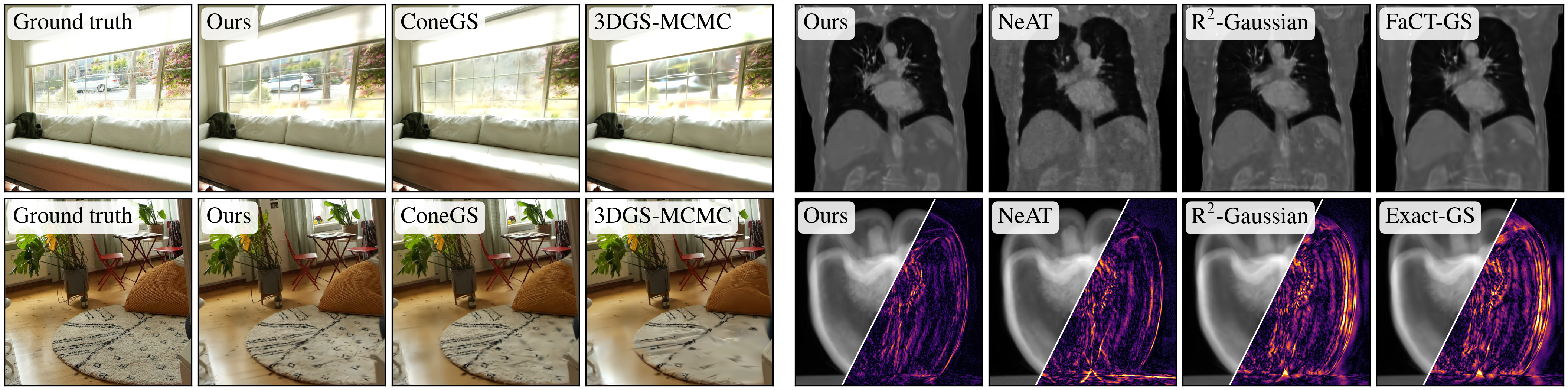}
\caption{%
Qualitative comparison. Left: crops of test views of \emph{alameda} and \emph{berlin} (Zip-NeRF). ConeGS and 3DGS-MCMC lose the street behind the window and smear the rug, both of which EViL preserves. Right: a slice of the synthetic \emph{chest} volume reconstructed from 25 views (top) and a held-out projection of the real \emph{pepper} scan from 25 projections (bottom), the latter split into the result (left) and its absolute error (right). On the real scan, R\textsuperscript{2}-Gaussian and Exact-GS use our pose correction.
}\label{fig:comparison}
\end{figure*}

%% file: tables/1_ct_synthetic.tex
\begin{table}[t]
\caption{%
Sparse-view CT on the 15 synthetic scenes of R\textsuperscript{2}-Gaussian~\cite{zha2024r2gaussian}: 3D PSNR, mean slice SSIM, and time (min). Exact-GS uses its exact rasterizer in the pipeline of R\textsuperscript{2}-Gaussian. The rows below the line replace our default Gaussian falloff and are not color coded. The {\setlength{\fboxsep}{0pt}\colorbox{1st}{\strut\,best\,}} and {\setlength{\fboxsep}{0pt}\colorbox{2nd}{\strut\,second best\,}} are color coded.
}\label{tab:ct_synthetic}
\centering
\setlength\tabcolsep{1.01pt}
\scriptsize
\begin{tabular}{lcccccc}
\toprule
 & \multicolumn{3}{c}{25 views} & \multicolumn{3}{c}{50 views} \\
\cmidrule(lr){2-4}\cmidrule(lr){5-7}
Method & 3D PSNR$^\uparrow$ & 3D SSIM$^\uparrow$ & Time$^\downarrow$ & 3D PSNR$^\uparrow$ & 3D SSIM$^\uparrow$ & Time$^\downarrow$ \\
\midrule
NeAT~\cite{ruckert2022neat}                            & 33.53 & 0.878 & 18.8 & 35.56 & 0.902 & 39.2 \\
R\textsuperscript{2}-Gaussian~\cite{zha2024r2gaussian} & 35.38 & 0.926 & 9.5 & 38.05 & \cellcolor{2nd}0.953 & 9.5 \\
Vol3DGS~\cite{talegaonkar2025vol3dgs}                  & 34.91 & 0.920 & 13.1 & 37.86 & 0.952 & 13.3 \\
Exact-GS~\cite{yang2026exactgs}                        & \cellcolor{2nd}35.39 & 0.926 & 29.2 & \cellcolor{2nd}38.08 & \cellcolor{1st}0.954 & 29.5 \\
FaCT-GS~\cite{pieta2026factgs}                         & 35.15 & \cellcolor{2nd}0.927 & \cellcolor{1st}0.9 & 37.78 & 0.951 & \cellcolor{1st}1.9 \\
Ours (Gaussian)                                        & \cellcolor{1st}36.30 & \cellcolor{1st}0.935 & \cellcolor{2nd}1.9 & \cellcolor{1st}38.79 & \cellcolor{2nd}0.953 & \cellcolor{2nd}2.1 \\
\midrule
Ours (Constant)                                        & 34.09 & 0.903 & 1.9 & 36.21 & 0.928 & 2.1 \\
Ours (Epanechnikov)                                    & 35.97 & 0.933 & 1.9 & 38.32 & 0.950 & 1.8 \\
\bottomrule
\end{tabular}
\end{table}

%% file: tables/2_ct_real.tex
\begin{table}[t]
\caption{%
Real cone-beam scans of NeAT~\cite{ruckert2022neat} with 25 projections (sparse view) and an $80^\circ$ arc (limited angle): mean masked PSNR and SSIM of the held-out projections and training time in minutes over the six scans (per scene in \cref{tab:per_scene_ct_real}). Rows grouped by calibration: nominal geometry, pose correction, and automatic calibration (geometry/photometry). The {\setlength{\fboxsep}{0pt}\colorbox{1st}{\strut\,best\,}} and {\setlength{\fboxsep}{0pt}\colorbox{2nd}{\strut\,second best\,}} are color coded.
}\label{tab:ct_real}
\centering
\setlength\tabcolsep{2.13pt}
\scriptsize
\begin{tabular}{c@{\hspace{3pt}}lcccccc}
\toprule
 & & \multicolumn{3}{c}{Sparse view (25 projections)} & \multicolumn{3}{c}{Limited angle ($80^\circ$)} \\
\cmidrule(lr){3-5}\cmidrule(lr){6-8}
 & Method & PSNR$^\uparrow$ & SSIM$^\uparrow$ & Time$^\downarrow$ & PSNR$^\uparrow$ & SSIM$^\uparrow$ & Time$^\downarrow$ \\
\midrule
\multirow{3}{*}{\rotatebox[origin=c]{90}{\tiny\shortstack{Raw\\data}}} & R\textsuperscript{2}-Gaussian~\cite{zha2024r2gaussian} & 36.60 & 0.934 & 156 & 29.69 & 0.856 & 125 \\
 & FaCT-GS~\cite{pieta2026factgs}                         & 35.57 & 0.930 & \cellcolor{1st}1.3 & 29.19 & 0.855 & \cellcolor{1st}4.6 \\
 & Ours                                                   & 36.61 & 0.931 & 7.6 & 29.77 & 0.856 & 7.4 \\
\midrule
\multirow{3}{*}{\rotatebox[origin=c]{90}{\tiny\shortstack{Pose\\correction}}} & R\textsuperscript{2}-Gaussian~\cite{zha2024r2gaussian} & 37.09 & 0.935 & 158 & 29.04 & 0.855 & 123 \\
 & Exact-GS~\cite{yang2026exactgs}                        & 36.92 & 0.934 & 567 & 28.91 & 0.852 & 538 \\
 & Ours                                                   & 37.41 & 0.933 & 7.7 & 29.01 & 0.853 & 7.3 \\
\midrule
\multirow{2}{*}{\rotatebox[origin=c]{90}{\tiny\shortstack{Auto-\\calib.}}} & NeAT~\cite{ruckert2022neat}                            & \cellcolor{2nd}38.61 & \cellcolor{2nd}0.941 & 26.1 & \cellcolor{2nd}32.31 & \cellcolor{1st}0.911 & 87 \\
 & Ours                                                   & \cellcolor{1st}39.86 & \cellcolor{1st}0.948 & \cellcolor{2nd}6.9 & \cellcolor{1st}32.40 & \cellcolor{2nd}0.901 & \cellcolor{2nd}6.6 \\
\bottomrule
\end{tabular}
\end{table}

%% file: tables/3_benchmark.tex
\begin{table*}[t]
\caption{%
Mip-NeRF~360~\cite{barron2022mipnerf360} at the scene-specific primitive budgets of Liu~\etal~\cite{liu2025betasplatting} and the four scenes of Zip-NeRF~\cite{barron2023ICCV} at a budget of 2M Gaussians. Training time of ConeGS includes the NeRF pretraining. On Zip-NeRF, the three relocation-based methods use an opacity regularization weight of 0.001 instead of the default 0.01. Ours w/o LR schedule omits the $\phi$ LR schedule and the parameter average after densification. PSNR also per environment and per region (see \cref{sec:suppl_fgbg}). Training times in minutes on one RTX 5090. The {\setlength{\fboxsep}{0pt}\colorbox{1st}{\strut\,best\,}} and {\setlength{\fboxsep}{0pt}\colorbox{2nd}{\strut\,second best\,}} are color coded. $^\dagger$ indicates re-implementation in our framework of contemporaneous work.
}\label{tab:benchmark}
\centering
\setlength\tabcolsep{5.33pt}
\scriptsize
\begin{tabular}{lcccccccc|cccc}
\toprule
 & \multicolumn{4}{c}{Mip-NeRF~360~\cite{barron2022mipnerf360}} & \multicolumn{2}{c}{PSNR by environment} & \multicolumn{2}{c}{PSNR by region} & \multicolumn{4}{c}{Zip-NeRF~\cite{barron2023ICCV}} \\
\cmidrule(lr){2-5} \cmidrule(lr){6-7} \cmidrule(lr){8-9} \cmidrule(lr){10-13}
Method & PSNR$^\uparrow$ & SSIM$^\uparrow$ & LPIPS$^\downarrow$ & Time$^\downarrow$ & Outdoor & Indoor & Foreground & Background & PSNR$^\uparrow$ & SSIM$^\uparrow$ & LPIPS$^\downarrow$ & Time$^\downarrow$ \\
\midrule
Hofer~\etal~\cite{hofer2026confidence} $^\dagger$  & 28.60 & 0.836 & 0.208 & 5.7 & 25.44 & 32.55 & 28.78 & 30.47 & 26.19 & 0.836 & 0.379 & 5.4 \\
\midrule
3DGS~\cite{kerbl3Dgaussians}          & 27.91 & 0.817 & 0.251 & 3.3 & 25.00 & 31.54 & 28.24 & 29.25 & 25.61 & 0.816 & 0.418 & 2.5 \\
3DGS-MCMC~\cite{kheradmand243dgsmcmc}  & 28.43 & 0.835 & 0.223 & 4.0 & \cellcolor{2nd}25.51 & 32.07 & 28.73 & 29.80 & 25.45 & 0.820 & 0.405 & 3.4 \\
ConeGS~\cite{baranowski2026conegs}     & 28.07 & 0.818 & 0.217 & 7.7 & 24.85 & 32.10 & 28.07 & 30.40 & \cellcolor{2nd}26.25 & 0.834 & 0.380 & 6.3 \\
Ours w/o LR schedule                                   & \cellcolor{2nd}28.66 & \cellcolor{2nd}0.837 & \cellcolor{2nd}0.208 & 8.7 & 25.49 & \cellcolor{2nd}32.62 & \cellcolor{2nd}28.85 & \cellcolor{2nd}30.48 & 26.21 & \cellcolor{2nd}0.837 & \cellcolor{2nd}0.376 & 8.8 \\
Ours                 & \cellcolor{1st}28.80 & \cellcolor{1st}0.838 & \cellcolor{1st}0.206 & 8.9 & \cellcolor{1st}25.52 & \cellcolor{1st}32.90 & \cellcolor{1st}28.95 & \cellcolor{1st}30.81 & \cellcolor{1st}26.55 & \cellcolor{1st}0.842 & \cellcolor{1st}0.373 & 8.9 \\
\bottomrule
\end{tabular}
\end{table*}

%% file: sections/5_discussion.tex
\section{Discussion}
\label{sec:discussion}
An error volume reconstructed in the loop is a viable error signal for densification,
without per-Gaussian parameters or a modified loss.
Two properties of the error signal likely limit its benefit.

\paragraph{Error Does Not Tell Missing from Superfluous}
A high value in the error volume states that the renderings are wrong along the rays through that point, but not whether a Gaussian is missing or superfluous there, \eg, a floater, and copying a Gaussian next to a floater can make it worse.
Sampling all relocation sources from the error volume alone reduced quality markedly on \emph{garden} (see \cref{sec:suppl_evil_ablation}), so EViL weights the error by the positional gradient and leaves the removal of Gaussians to the impact-based relocation.
Comparing the error volume with the density of the radiance field could give the error a sign.

\paragraph{Unknown Depth of the Error in Under-Observed Regions}
In regions that few training views observe, typically the background, the error volume shares the ambiguity of the radiance field, since little parallax determines at which depth along the rays a visible error lies.
The surface weighting of \cref{eq:surface_weight} resolves this only where the radiance field already has a confident surface. 
Monocular depth priors aligned to the scene could provide the missing constraint~\cite{yang2024depthanythingv2}.

\paragraph{Cost and Scope}
The CT rendering and backward pass of the error volume make EViL the slowest method in \cref{tab:benchmark}.
Since error volumes of 30k to 1M primitives performed alike at small 3DGS budgets (see \cref{sec:suppl_evil_ablation}), a smaller error volume would likely reduce this cost, as would a lower update frequency at the price of a staler error estimate.
The error volume is independent of the representation it diagnoses, so any renderer that produces an error map and a depth estimate could feed it.
Beyond placing primitives, it could steer view sampling, set the primitive budget per scene by the remaining error mass, or show where a reconstruction cannot be trusted, complementing uncertainty estimates derived from the radiance field itself~\cite{jiang2024fisherrf, goli2024bayesrays}.

%% file: sections/6_conclusion.tex
\section{Conclusion}
\label{sec:conclusion}
We presented Lagrangian-CT, a cone-beam CT framework that integrates ellipsoidal primitives with three density falloffs exactly along rays, rasterizes them without sorting, and models real scanners with a physically-plausible detector model, reaching state-of-the-art quality on synthetic and real scans in minutes per volume.
Building on it, EViL treats the per-pixel training loss of 3DGS as projections of a 3D error volume, reconstructs that volume online, and uses it to decide which Gaussians are densified, surpassing previous works at equal budgets without additional learned per-Gaussian parameters.
We release both frameworks and believe that an explicit, representation-independent error volume is useful beyond densification.

%% file: sections/7_acks.tex
\section*{Acknowledgments}
We thank Timon Scholz and Kjell Keune for their contributions to the software infrastructure supporting this work.
We also thank Jannis Möller for sharing computational resources.
This work was partially funded by the DFG projects ``Real-Action VR'' (ID 523421583) and ``Increasing Realism of Omnidirectional Videos in Virtual Reality'' (ID 491805996).

%% file: sections/X_suppl.tex
\section{Lagrangian-CT Details}
\label{sec:suppl_lagrangianct}

\subsection{Clipped Line Integrals}
With the notation of \cref{eq:line_integral}, a ray clipped to the depth range $[z_\mathrm{near}, z_\mathrm{far}]$ enters and leaves the primitive at the local arc lengths $s_0=\max(s_\mathrm{near}, -h)$ and $s_1=\min(s_\mathrm{far}, h)$, where $s_\mathrm{near}$ and $s_\mathrm{far}$ are the arc lengths of the two clipping planes measured from the ray's point closest to the primitive center.
For $s_0<s_1$, the segment integrals of the three falloffs are
\begin{align}
L_\mathrm{const} &= s_1 - s_0,\\
L_\mathrm{epan} &= \left(1 - \nicefrac{r^2}{c}\right)(s_1 - s_0) - \frac{s_1^3 - s_0^3}{3c},\\
L_\mathrm{gauss} &= \sqrt{\nicefrac{\pi}{2}}\, e^{-r^2/2}\left(\operatorname{erf}\!\left(\nicefrac{s_1}{\sqrt{2}}\right) - \operatorname{erf}\!\left(\nicefrac{s_0}{\sqrt{2}}\right)\right),
\end{align}
and they reduce to the closed forms of \cref{fig:primitives} for $s_0=-h$ and $s_1=h$.
The derivatives with respect to $r^2$ consist of the derivative of the integrand and, for every bound that lies at the cutoff, the derivative of $h$, which is $-\nicefrac{1}{2h}$ and therefore unbounded at exact tangency.
For the constant falloff, where the integrand does not vanish at the cutoff, we guard the division by a small epsilon. For the Epanechnikov kernel, the integrand vanishes at the cutoff, and for the truncated Gaussian it is $\nicefrac{1}{255}$ and the term is small.
The derivatives with respect to the clipped bounds are the integrand at the respective bound.
Whether a primitive can be clipped by the depth range at all is decided once per primitive from the depth range of its cutoff ellipsoid, so that unclipped primitives, the vast majority, use the cheaper unclipped integral.
The bounding box of the reconstruction volume is intersected with every pixel ray by a slab test, which yields a per-pixel depth range that replaces the near and far planes of the camera, and primitives whose extent lies inside the box skip the test, so the clipping costs the same as the camera clipping alone. The real scans run without the box, since the scanned object defines none.

\subsection{Differentiable Rendering}
\label{sec:suppl_rendering}
The rasterizer of Lagrangian-CT follows the tile-based pipeline of Faster-GS~\cite{hahlbohm2026fastergs}: a per-primitive preprocess kernel culls primitives against the view frustum and emits per-tile instances, and the blend kernel accumulates \cref{eq:line_integral} for all instances of a tile per pixel.
Since optical depth accumulates without early termination, every emitted instance has to be processed, which makes the exact per-tile culling of StopThePop~\cite{radl2024stopthepop} more important than in alpha blending.
The preprocess kernel tests every primitive against the four side planes of the view frustum and against the depth range, both with the exact depth extent of the cutoff ellipsoid, so primitives whose center lies behind the camera or beyond the far plane are kept as long as part of their support is visible.
Primitives that contain the camera center are flagged and assigned full-screen bounds, since the projection of their silhouette is undefined. They are rendered as well, which matters for EViL, where cameras sit inside the scene.
For all other primitives, the screen-space bounding box and the exact set of overlapped 16\texttimes16 pixel tiles follow from the silhouette ellipse of the projected cutoff ellipsoid~\cite{gumhold2003ellipsoids}, which we obtain from its dual conic, and the exact tile test of StopThePop~\cite{radl2024stopthepop}. Compared to the tightest screen-space rectangle around the cutoff ellipsoid~\cite{steiner2025aaags, hahlbohm2025htgs}, this ellipse overlaps fewer tiles but requires non-degenerate ellipsoids, which the anti-aliasing filter guarantees.
Since the optical depth is additive, instances need no depth key and are written at offsets from a prefix sum over the per-primitive tile counts, and the forward pass is deterministic.
The blend kernel accumulates the line integrals of all instances of a tile in chunks of 128, resolving per-chunk partial sums in a fixed order. Each thread blends two vertically adjacent pixels, which halves the per-instance loads, and the error function of the Gaussian line integral is evaluated with the approximation of Abramowitz and Stegun~\cite{abramowitz1964handbook} (maximum error $1.5\cdot10^{-7}$), neither of which changes the results.
As the ray offsets of the pixels in a tile are linear in the pixel position, the quantities $\lVert\mathbf{d}'_i\rVert^2$ and $r^2$ are quadratic in the pixel offset from the projected center, and we hoist their coefficients out of the pixel loop following TC-GS~\cite{liao2025tensorcoregs}, expanding around the projected center clamped to the tile for numerical stability.
In the backward pass, which follows the per-Gaussian design of Mallick~\etal~\cite{taming3dgs}, one warp processes a bucket of 32 instances and each lane accumulates the gradients of one primitive over the 256 pixels of the tile, so that only per-primitive results are written with atomics. A separate kernel applies the chain rule from the local frame to the quaternion, scales, and mean once per primitive. Parameters are updated with the fused Adam of Faster-GS.

\subsection{Anti-Aliasing Filter}
The pixel footprint at depth $z$ of a primitive is $\nicefrac{z}{f}$ for focal length $f$.
Following AAA-Gaussians~\cite{steiner2025aaags}, we add the variance $\kappa\,(\nicefrac{z}{f})^2$ to the three variances of a primitive in its local frame before rendering, where $\kappa=\nicefrac{1}{c}$ is chosen per falloff such that the filter's support, \ie, its cutoff at $c$, has a radius of exactly one pixel.
We scale the density by the square root of the ratio of the determinants of the original and the dilated covariance, which preserves the primitive's mass.
In addition, we use the 3D filter of Mip-Splatting~\cite{yu2024mip} with the implementation of Faster-GS~\cite{hahlbohm2026fastergs}, \ie, it is applied as a lower bound on the raw scales after every optimizer step.
The bound keeps primitives from shrinking below the sampling resolution. Since the source of a CT scanner orbits the object at a fixed distance, we use one bound for all primitives, the scale at which the cutoff radius equals one pixel at the smallest depth of any corner of the scene's bounding box in any training view, instead of a per-primitive minimum over the views that rendered it. We found that both give the same quality, and the global bound needs no bookkeeping during densification.

\subsection{Hyperparameters}
\label{sec:suppl_ct_hyperparameters}
Lagrangian-CT uses the adaptive density control (ADC) of 3DGS~\cite{kerbl3Dgaussians} as implemented in Faster-GS~\cite{hahlbohm2026fastergs} and changes it in the following points.
From R\textsuperscript{2}-Gaussian~\cite{zha2024r2gaussian}, we take the exponential decay of the learning rates of the primitives by one order of magnitude, the base learning rates of $2\cdot10^{-4}$ for the means, $5\cdot10^{-3}$ for the scales, and $10^{-3}$ for the rotations, the gradient threshold of $5\cdot10^{-5}$, the number of 50k initial points, the pruning of primitives outside the reconstruction volume, and the omission of the opacity reset.
Primitives are cloned up to a scale of 3.64\% of the camera extent and split above it, which is the limit of R\textsuperscript{2}-Gaussian on the synthetic scenes.
The remaining changes are ours.
The densities are optimized in log space with a base learning rate of 0.05, and the D-SSIM term is disabled once densification ends (\cref{sec:ct_optimization}).
The total variation regularizer has a weight of 0.02 instead of the 0.05 of R\textsuperscript{2}-Gaussian, which is worse at 50 views (\cref{tab:ct_ablation}).
The densification criterion is the positional gradient with respect to the 3D mean instead of the screen-space mean, since the primitives are evaluated in 3D.
A clone receives half of the density of its original, and the two children of a split receive 1.6\texttimes\ the density at the 0.625\texttimes\ scale of 3DGS, which keeps the optical depth through their centers.
Primitives are pruned below an opacity equivalent of 0.001 instead of 0.005, since the primitives of a volume are far less opaque than those of a surface.
The constant and the Epanechnikov falloff are initialized such that their support covers the $\nicefrac{1}{255}$ truncation of the initial Gaussian.
For the visual hull, the air level of a projection is the median optical depth of its least attenuated $\nicefrac{1}{16}$ corner, the threshold on the 5\texttimes5-averaged optical depth is the standard deviation of that corner (at least 0.002), and the hull is dilated by one pixel.

\subsection{Detector Model}
The beam-hardening response in \cref{eq:ct_ppisp} uses four components per detector with weights parametrized by a softmax and attenuations by an exponential, and the attenuations are normalized by $\sum_m w_m a_m$ so that $g'(0)=1$.
The response is initialized close to the identity with attenuations spread over $\pm1\%$, since exactly equal components would never separate.
The flat-field offset is a quadratic polynomial in the detector coordinates $(u,v)$ normalized by the longer side, without constant term, which the projection offsets carry. A low polynomial order keeps the flat field from absorbing the object, which stays roughly centered in all projections.
The projection offsets are initialized with the median optical depth of the least attenuated $\nicefrac{1}{16}$ corner of each projection, as uniform fog in the volume adds an almost constant optical depth for narrow cone beams and would otherwise absorb this offset.
The pose correction consists of an axis-angle rotation and a translation in camera space.
Both calibrations run as fused CUDA kernels: the pose correction is applied to the view transform, and its gradient is reduced per thread block from the per-primitive gradients with respect to that transform in the preprocess backward kernel, and the photometric model and its parameter gradients are evaluated per pixel with a block reduction.
Together they add less than 0.1~ms per training iteration.
All detector parameters are optimized with Adam using a learning rate that decays exponentially from $2\cdot10^{-3}$ to $2\cdot10^{-5}$ and is delayed by the warm-up of Mip-NeRF~\cite{barron2021mipnerf}, \ie, it is additionally scaled by a factor that rises smoothly from 0.01 to 1 over the first 5k iterations.
The offsets use a tenth of this rate, since the near-gauge direction of a uniform fog leaves them nearly unconstrained and larger steps let them drift, and the pose correction uses a hundredth.
On the real scans of NeAT~\cite{ruckert2022neat}, we also found that a single global pose correction suffices and that additional per-projection poses do not help.

\section{Additional CT Experiments}
\label{sec:suppl_ct_ablation}
\input{figures/X1_ct_comparison_synthetic}
\input{figures/X2_ct_comparison_real}
\input{tables/X1_ct_ablation}
\input{tables/X2_ct_real_ablation}
\cref{tab:ct_ablation} ablates the 3D total variation regularizer and the initialization of Lagrangian-CT on the synthetic benchmark.
The regularizer improves both settings, most at 25 views, and the larger weight of R\textsuperscript{2}-Gaussian is worse at 50 views.
The initialization rows compare the thresholded FDK point cloud of R\textsuperscript{2}-Gaussian, uniformly random points in the region of the bounding box that the projections cover, and our visual-hull initialization with backprojected densities. Our initialization is the best at 25 views and on par with the FDK point cloud at 50 views, while random points are behind in both settings.
We found the same trends with the Epanechnikov falloff.
\cref{tab:ct_real_ablation} adds the components of our automatic calibration one at a time on the real scans of NeAT in the sparse-view setting. Every component improves the result, the flat field mainly in SSIM, and the beam-hardening response adds the most PSNR, mainly on the \emph{ceramic coral} and \emph{pepper} scans.
\cref{fig:ct_comparison_synthetic,fig:ct_comparison_real} compare slices of the reconstructions of all methods on both datasets.
On the synthetic scenes, the Gaussian-based baselines show needle-shaped artifacts at 25 views, of which our reconstructions contain fewer, and NeAT shows the blocks of its octree.
On the real scans, the methods without a detector model reconstruct blurred structures, whereas NeAT and our method recover fine detail, and NeAT leaves residual density in blocks around the objects.

\section{EViL Details}
\label{sec:suppl_evil}
\input{figures/X3_error_volume_views}
\input{figures/X4_error_volume}

\subsection{Error Volume}
\label{sec:suppl_error_volume}

\paragraph{Surface Weighting}
\cref{fig:error_volume_views} renders the error volume of a trained model from a test view with and without the surface weighting of \cref{eq:surface_weight}.
Without the weighting, every ray accumulates the error mass of all regions it passes, and the projection saturates in large parts of the view.
With it, the mass outside a depth band around the rendered surface is suppressed.
The band widens with the depth variance of the 3DGS model, so more of the volume counts where its depth is ambiguous, \eg, at the see-through backrest of the chair.
The error volume is fitted through the same weighting, so each training view constrains it near the surfaces that view sees.

\paragraph{During Training}
\cref{fig:error_volume} follows a training view through the optimization and shows the rendering, the error map, and the error volume at three iterations together with the Gaussians that the following densification step places.
As the 3DGS model improves, the projected error shrinks, and the error volume follows.

\subsection{Implementation}
\label{sec:suppl_evil_implementation}
Both models share one CUDA extension.
It combines the fused rasterizer of Faster-GS, which additionally outputs the depth statistics of \cref{eq:surface_weight} and accumulates the impact and the error score of every Gaussian in its backward pass, with the Lagrangian-CT renderer extended by the surface weighting.
The error volume adds one CT forward and backward pass per iteration.

\paragraph{Hyperparameters}
EViL builds on the relocation-based densification of 3DGS-MCMC~\cite{kheradmand243dgsmcmc} as implemented in Faster-GS~\cite{hahlbohm2026fastergs}, and \cref{sec:error_densification} states its source selection, schedule, and loss.
In addition, the 3DGS model uses the opacity learning rate of 0.025 of ADC instead of the 0.05 of 3DGS-MCMC, and every relocation moves up to 10\% of the Gaussians with the lowest impact~\cite{hofer2026confidence}.
The error volume uses the learning rates of Lagrangian-CT (\cref{sec:suppl_ct_hyperparameters}).
Where the sparse point cloud exceeds its budget, the points are subsampled by farthest point sampling, and every error primitive starts with the nearest-neighbor spacing as its scale and an opacity equivalent of 0.1.
Its relocation treats error primitives below an opacity equivalent of $10^{-4}$ as dead and, every fourth step, also moves up to 10\% of the error primitives that explained the least error since the last relocation, which keeps both models from stalling once their budgets are reached.
Copies share the mass of their source.

\section{Additional EViL Experiments}
\label{sec:suppl_evil_ablation}
\input{figures/X5_qualitative}
\input{tables/X3_budgets}

\subsection{Qualitative Comparison}
\label{sec:suppl_qualitative}
\cref{fig:qualitative} shows crops of test views for 3DGS-MCMC, ConeGS, the confidence-aware densification of Hofer~\etal, and EViL.
The differences are largest in the background and behind glass, where 3DGS-MCMC and ConeGS lose content that EViL and the confidence-aware densification reconstruct.

\subsection{Foreground--Background Evaluation}
\label{sec:suppl_fgbg}
We adopt the approach of Hofer~\etal~\cite{hofer2026confidence}.
For every ground-truth test image, we predict relative depth with Depth Anything V2~\cite{yang2024depthanythingv2} and align it per image to the COLMAP points observed in that image with a least-squares fit of scale and shift in inverse depth and one trimming pass.
The background mask of a scene consists of the farthest 25\% of all its test pixels, the foreground mask of the rest, with a $\pm5\%$ quantile band around the cut excluded and both masks eroded by 3 pixels (\cref{fig:region_masks}).
PSNR, SSIM, and LPIPS are averaged inside each mask, and views in which a mask is empty are skipped.
The masks depend only on the ground truth and are shared by all methods.

\subsection{Budgets and Training Length}
\label{sec:suppl_budgets}

\paragraph{Budgets}
\cref{tab:budgets} compares the three relocation-based methods at fixed budgets of 100k and 500k Gaussians.
EViL and the confidence-aware densification of Hofer~\etal are clearly ahead of 3DGS-MCMC at both budgets.
Between the two, EViL is ahead in PSNR, while SSIM and LPIPS are on par.
Both share the relocation and growth schedule, and EViL also uses the LR schedule of \cref{tab:benchmark}.

\input{tables/X4_error_volume_size}
\paragraph{Error-Volume Size}
\cref{tab:error_volume_size} varies the budget of the error volume at the same two budgets of Gaussians.
Error volumes of 30k to 1M error primitives perform alike at both budgets (\cf~\cref{sec:discussion}).

\paragraph{Training Length}
\cref{tab:convergence} compares EViL with 3DGS-MCMC and our implementation of Hofer~\etal for training runs of 5k to 30k iterations.
For the shorter runs, the whole schedule is compressed by the same factor, and the growth per densification step is raised such that the budget is reached at the same share of the training.
EViL is ahead at every length, by a small margin over Hofer~\etal and by a larger one over 3DGS-MCMC, which grows as the training gets shorter.
An EViL iteration takes about twice as long as one of 3DGS-MCMC (\cref{tab:benchmark}), so fewer iterations do not mean less training time, and methods that target fast training directly~\cite{ren2026fastgs, lyu2026structureaware} are complementary and not compared here.

\input{figures/X6_region_masks}
\input{tables/X5_convergence}
\input{tables/X6_per_scene_evil}
\input{tables/X7_per_scene_ct}
\input{tables/X8_per_scene_ct_real}
\paragraph{Source Selection}
In early experiments, we found that sampling all sources of the relocation in proportion to the error volume instead of by opacity as in 3DGS-MCMC reduces quality markedly on \emph{garden}, which is why EViL combines the error with the positional gradient (\cf~\cref{sec:discussion}).

\section{Per-Scene Results}
\label{sec:suppl_per_scene}
\cref{tab:per_scene_evil} lists the per-scene results and training times of \cref{tab:benchmark}, and \cref{tab:per_scene_ct,tab:per_scene_ct_real} list the per-scene results of the CT experiments of \cref{tab:ct_synthetic,tab:ct_real}.
Among our three falloffs, the Gaussian falloff wins most scenes at both view counts, and the constant falloff loses the most PSNR on \emph{head}, \emph{pepper}, \emph{teapot}, \emph{engine}, and \emph{mount}, but little on \emph{foot} and \emph{backpack}.

%% file: figures/X1_ct_comparison_synthetic.tex
\begin{figure*}[t]
\centering
\setlength\tabcolsep{0pt}
\scriptsize
\begin{tabular}{*{8}{p{0.125\linewidth}<{\centering}}@{}}
Full slice & NeAT~\cite{ruckert2022neat} & R\textsuperscript{2}-Gaussian~\cite{zha2024r2gaussian} & Vol3DGS~\cite{talegaonkar2025vol3dgs} & Exact-GS~\cite{yang2026exactgs} & FaCT-GS~\cite{pieta2026factgs} & Ours & Ground truth
\end{tabular}
\includegraphics[width=\linewidth]{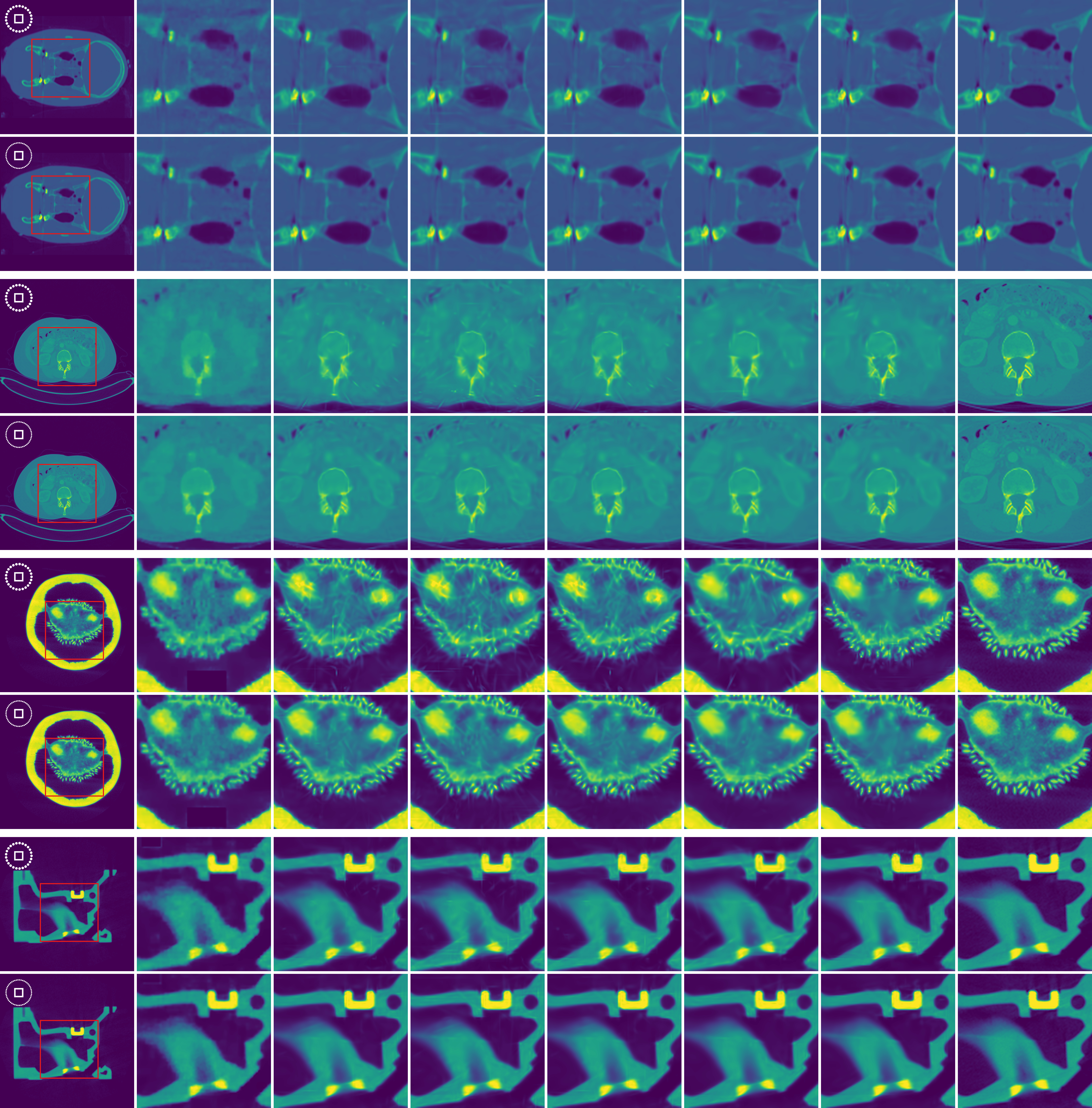}
\caption{%
Qualitative comparison on the synthetic scenes \emph{head}, \emph{pancreas}, \emph{pepper}, and \emph{engine} of R\textsuperscript{2}-Gaussian~\cite{zha2024r2gaussian} (top to bottom). For each scene, the upper row is reconstructed from 25 and the lower row from 50 views, whose source positions are drawn in the corner of the first column. The first column shows the full ground-truth slice, and the other columns show the marked crop of the reconstructions. Densities are color coded from zero (purple) to the largest density of the ground-truth crop (yellow).
}\label{fig:ct_comparison_synthetic}
\end{figure*}

%% file: figures/X2_ct_comparison_real.tex
\begin{figure*}[t]
\centering
\setlength\tabcolsep{0pt}
\footnotesize
\begin{tabular}{*{6}{p{0.1666\linewidth}<{\centering}}@{}}
Input projection & FaCT-GS~\cite{pieta2026factgs} & R\textsuperscript{2}-Gaussian~\cite{zha2024r2gaussian} & Exact-GS~\cite{yang2026exactgs} & NeAT~\cite{ruckert2022neat} & Ours
\end{tabular}
\includegraphics[width=\linewidth]{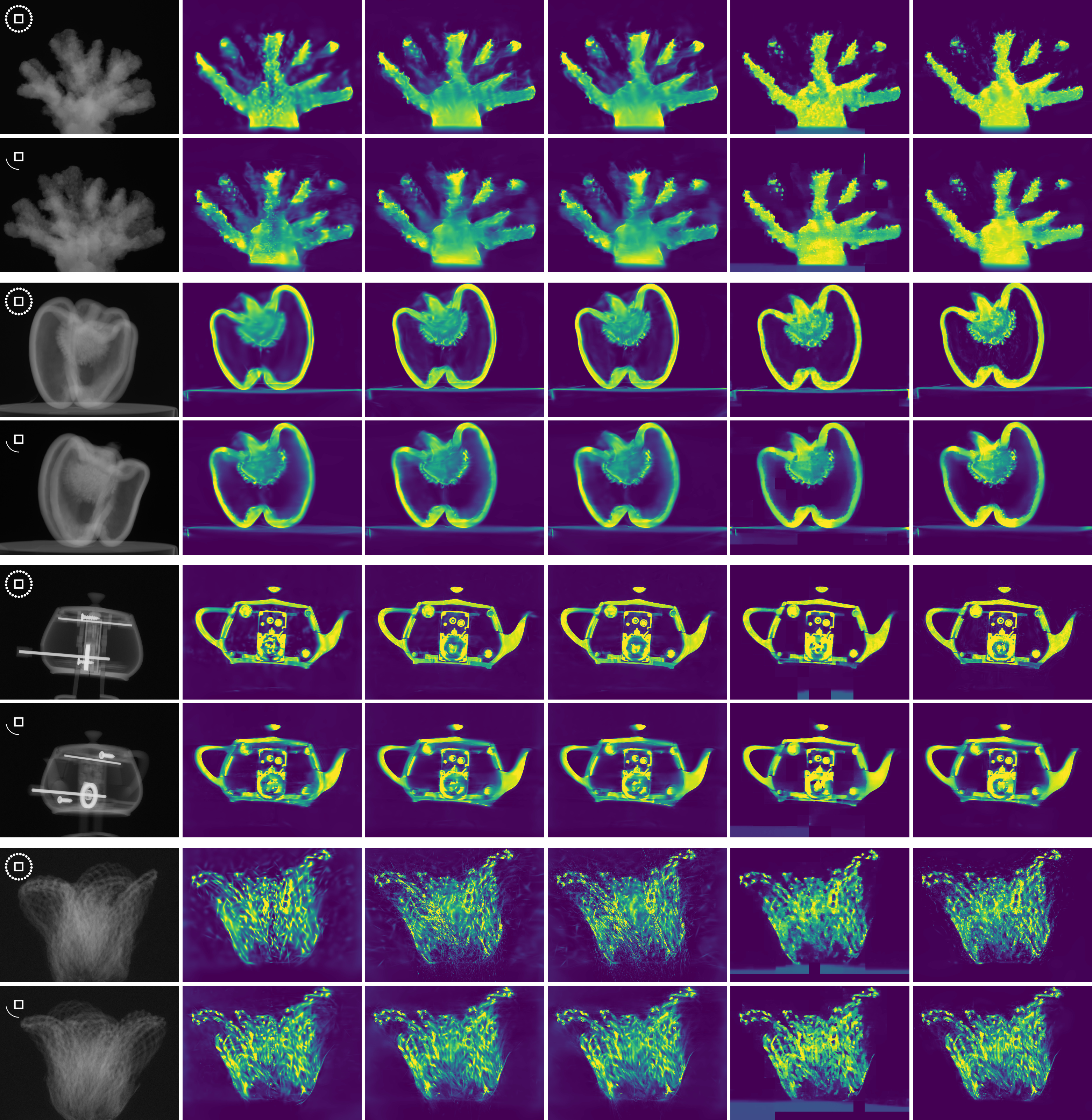}
\caption{%
Qualitative comparison on the real scans \emph{ceramic coral}, \emph{pepper}, \emph{teapot}, and \emph{textile flower} of NeAT~\cite{ruckert2022neat} (top to bottom). For each scan, the upper row is reconstructed from 25 projections (sparse view) and the lower row from an $80^\circ$ arc (limited angle). The first column shows one input projection with the source positions of the scan in its corner, and the other columns show a vertical slice of the reconstructed volume, with densities color coded from zero (purple) to the 99.5th percentile of the volume (yellow). As in \cref{tab:ct_real}, FaCT-GS reconstructs from the raw data, R\textsuperscript{2}-Gaussian and Exact-GS use our pose correction, and NeAT and our method calibrate automatically.
}\label{fig:ct_comparison_real}
\end{figure*}

%% file: tables/X1_ct_ablation.tex
\begin{table}[t]
\caption{%
Lagrangian-CT ablation on the 15 synthetic scenes of R\textsuperscript{2}-Gaussian~\cite{zha2024r2gaussian}: 3D PSNR and mean slice SSIM. TV denotes the weight of the 3D total variation regularizer, which is 0.02 in Ours. Ours is the row Ours (Gaussian) of \cref{tab:ct_synthetic}.
}\label{tab:ct_ablation}
\centering
\setlength\tabcolsep{5.02pt}
\scriptsize
\begin{tabular}{lcccc}
\toprule
 & \multicolumn{2}{c}{25 views} & \multicolumn{2}{c}{50 views} \\
\cmidrule(lr){2-3}\cmidrule(lr){4-5}
Configuration & 3D PSNR$^\uparrow$ & 3D SSIM$^\uparrow$ & 3D PSNR$^\uparrow$ & 3D SSIM$^\uparrow$ \\
\midrule
No TV                                       & 34.73 & 0.920 & 38.04 & 0.948 \\
TV 0.05                                     & 36.19 & 0.935 & 38.08 & 0.950 \\
\midrule
FDK initialization~\cite{zha2024r2gaussian} & 36.15 & 0.934 & 38.81 & 0.954 \\
Random points                               & 35.82 & 0.928 & 38.63 & 0.953 \\
\midrule
Ours                                        & 36.30 & 0.935 & 38.79 & 0.953 \\
\bottomrule
\end{tabular}
\end{table}

%% file: tables/X2_ct_real_ablation.tex
\begin{table}[t]
\caption{%
Ablation of our automatic calibration on the six real scans of NeAT~\cite{ruckert2022neat} with 25 projections (mean masked PSNR and SSIM of the held-out projections as in \cref{tab:ct_real}). Each row adds one component to the previous one. The first, second, and last row are the Ours rows of \cref{tab:ct_real}.
}\label{tab:ct_real_ablation}
\centering
\setlength\tabcolsep{23.17pt}
\scriptsize
\begin{tabular}{lcc}
\toprule
Configuration & PSNR$^\uparrow$ & SSIM$^\uparrow$ \\
\midrule
Nominal geometry       & 36.61 & 0.931 \\
~~+ pose correction    & 37.41 & 0.933 \\
~~+ projection offsets & 37.73 & 0.938 \\
~~+ flat field         & 37.75 & 0.944 \\
~~+ beam hardening     & 39.86 & 0.948 \\
\bottomrule
\end{tabular}
\end{table}

%% file: figures/X3_error_volume_views.tex
\begin{figure*}[t]
\centering
\setlength\tabcolsep{0pt}
\footnotesize
\begin{tabular}{*{4}{p{0.25\linewidth}<{\centering}}@{}}
Rendering & Depth & Error volume & Without surface weighting
\end{tabular}
\includegraphics[width=\linewidth]{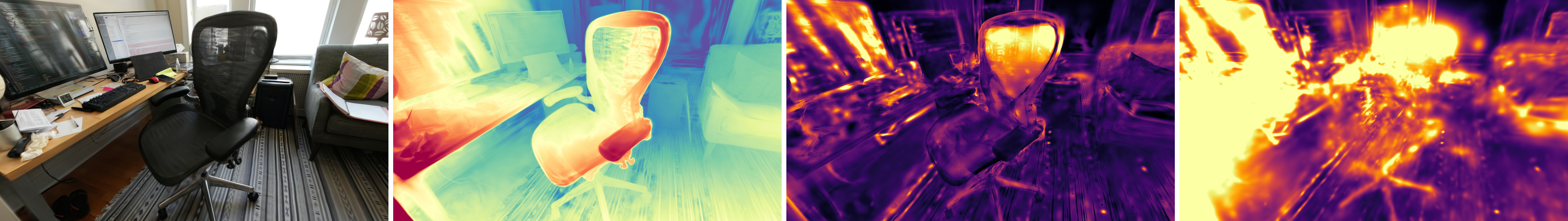}
\caption{%
Error volume of EViL on \emph{nyc} (Zip-NeRF) after training. For a test view, we show the rendering and the depth of the 3DGS model, the error volume rendered from the same view with the surface weighting of \cref{eq:surface_weight}, which shows where the visible surfaces are wrong, and the error volume without it, where the projection also accumulates the error mass in front of and behind them.
}\label{fig:error_volume_views}
\end{figure*}

%% file: figures/X4_error_volume.tex
\begin{figure*}[t]
\centering
\setlength\tabcolsep{0pt}
\footnotesize
\begin{tabular}{*{4}{p{0.25\linewidth}<{\centering}}@{}}
Rendering & Error map & Error volume & New Gaussians
\end{tabular}
\includegraphics[width=\linewidth]{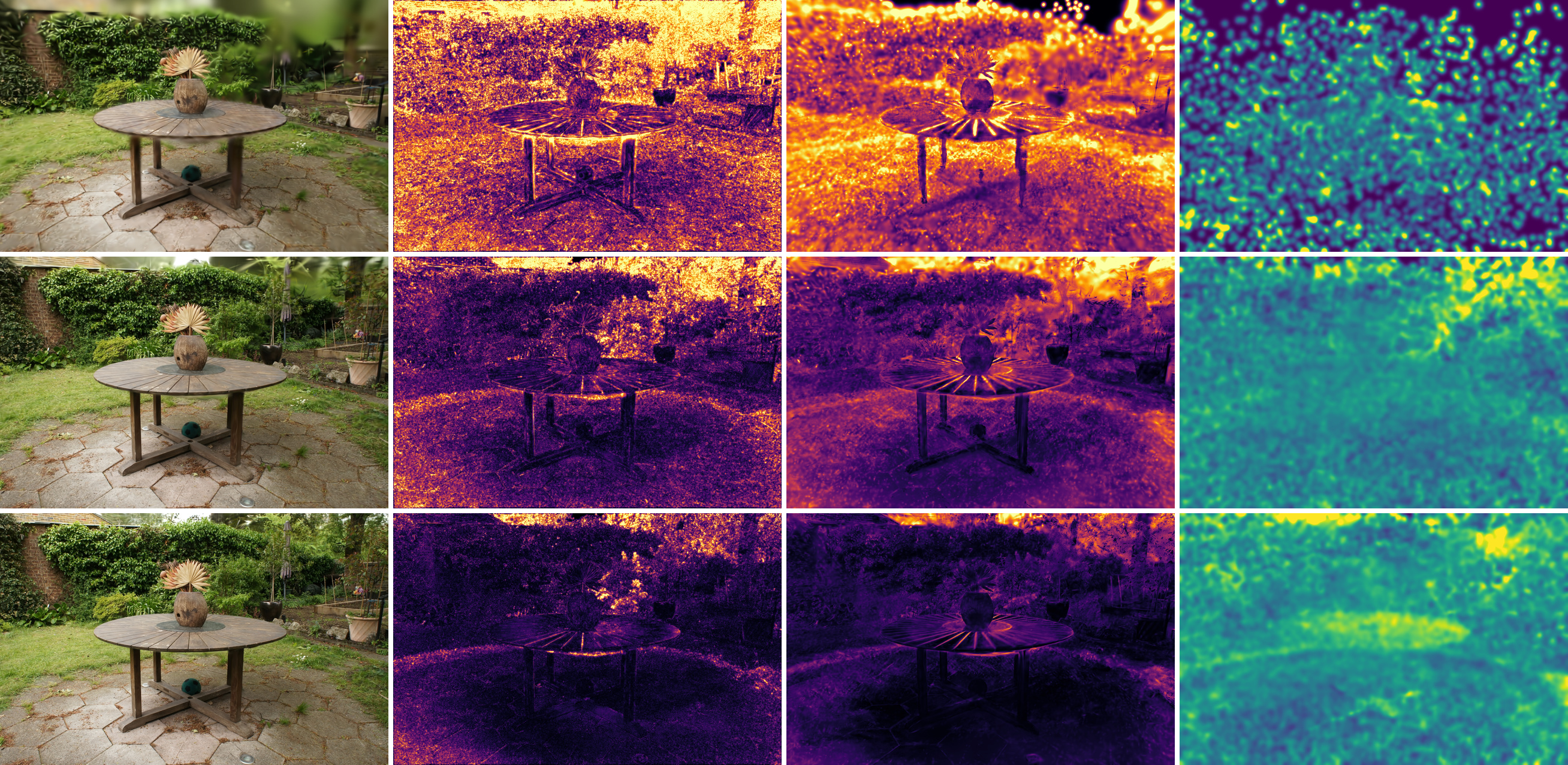}
\caption{%
Error volumes in the loop. For a training view of \emph{garden} after 1k, 5k, and 15k iterations (top to bottom), we show the rendering, the error map that serves as the projection of the error volume (\cref{eq:error_map}), the absorption $1-\exp(-\tau_e)$ of the error volume rendered from the same view on the same color scale, and the Gaussians that the following densification step relocates or adds as their share among the Gaussians at each pixel, scaled per panel. The error volume aggregates the loss of all training views in 3D and follows the error map as the 3DGS model improves. It concentrates in the distant foliage, on the thin structures of the table and plants, and at the rim of the disc under the vase. Once the error volume has its full weight in the source selection (5k), the share of new Gaussians is highest where the error volume is high, most visibly in the distant foliage.
}\label{fig:error_volume}
\end{figure*}

%% file: figures/X5_qualitative.tex
\begin{figure*}[t]
\centering
\setlength\tabcolsep{0pt}
\footnotesize
\begin{tabular}{*{5}{p{0.2\linewidth}<{\centering}}@{}}
3DGS-MCMC~\cite{kheradmand243dgsmcmc} & ConeGS~\cite{baranowski2026conegs} & Hofer~\etal~\cite{hofer2026confidence} & Ours & Ground truth
\end{tabular}
\includegraphics[width=\linewidth]{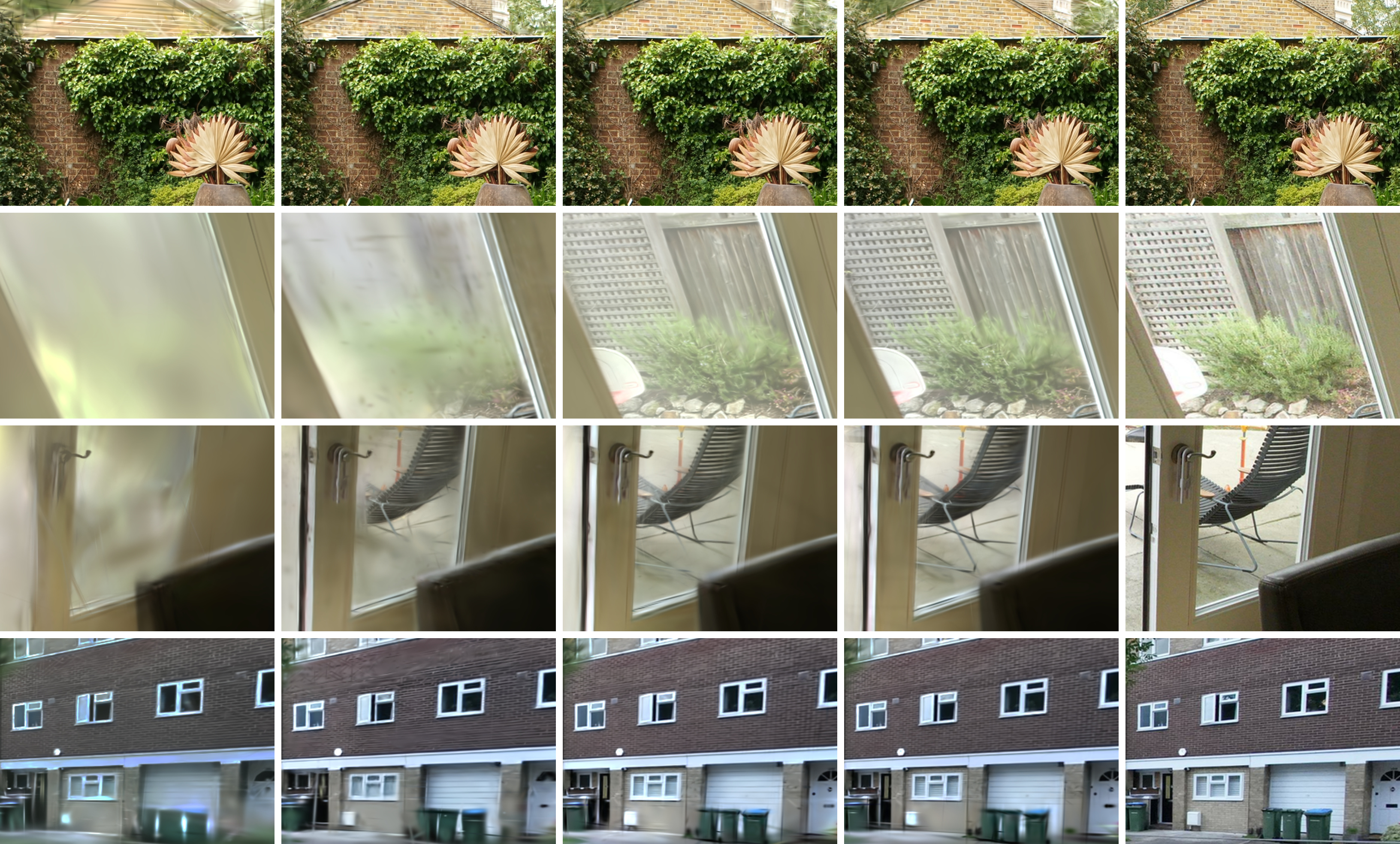}
\caption{%
Qualitative comparison on test views of \emph{garden} (Mip-NeRF~360, top) and of \emph{alameda} and \emph{london} (Zip-NeRF). 3DGS-MCMC loses the roof behind the wall, the garden and the chair behind the glass doors, and the bins across the street. ConeGS loses the garden and blurs the chair and the bins. The confidence-aware densification of Hofer~\etal and EViL reconstruct all of them, EViL with less haze behind the glass.
}\label{fig:qualitative}
\end{figure*}

%% file: tables/X3_budgets.tex
\begin{table}[t]
\caption{%
Fixed primitive budgets on Mip-NeRF~360: the three relocation-based methods at 100k and 500k Gaussians, averaged over two runs per scene. The {\setlength{\fboxsep}{0pt}\colorbox{1st}{\strut\,best\,}} is color coded.
}\label{tab:budgets}
\centering
\setlength\tabcolsep{2.53pt}
\scriptsize
\begin{tabular}{lcccccc}
\toprule
 & \multicolumn{3}{c}{100k} & \multicolumn{3}{c}{500k} \\
\cmidrule(lr){2-4}\cmidrule(lr){5-7}
Method & PSNR$^\uparrow$ & SSIM$^\uparrow$ & LPIPS$^\downarrow$ & PSNR$^\uparrow$ & SSIM$^\uparrow$ & LPIPS$^\downarrow$ \\
\midrule
3DGS-MCMC~\cite{kheradmand243dgsmcmc}              & 26.08 & 0.737 & 0.393 & 27.75 & 0.807 & 0.291 \\
Hofer~\etal~\cite{hofer2026confidence} (our impl.) & 26.70 & 0.749 & \cellcolor{1st}0.383 & 28.30 & 0.820 & \cellcolor{1st}0.272 \\
Ours                                               & \cellcolor{1st}26.91 & \cellcolor{1st}0.750 & 0.384 & \cellcolor{1st}28.50 & \cellcolor{1st}0.821 & 0.274 \\
\bottomrule
\end{tabular}
\end{table}

%% file: tables/X4_error_volume_size.tex
\begin{table}[t]
\caption{%
Size of the error volume on Mip-NeRF~360: EViL with 30k to 300k error primitives at budgets of 100k and 500k Gaussians, averaged over two runs per scene. Ours uses 1M error primitives and is the row Ours of \cref{tab:budgets}.
}\label{tab:error_volume_size}
\centering
\setlength\tabcolsep{4.84pt}
\scriptsize
\begin{tabular}{lcccccc}
\toprule
 & \multicolumn{3}{c}{100k} & \multicolumn{3}{c}{500k} \\
\cmidrule(lr){2-4}\cmidrule(lr){5-7}
Error primitives & PSNR$^\uparrow$ & SSIM$^\uparrow$ & LPIPS$^\downarrow$ & PSNR$^\uparrow$ & SSIM$^\uparrow$ & LPIPS$^\downarrow$ \\
\midrule
30k  & 26.90 & 0.750 & 0.384 & 28.52 & 0.821 & 0.273 \\
100k & 26.94 & 0.750 & 0.384 & 28.51 & 0.821 & 0.274 \\
300k & 26.93 & 0.750 & 0.384 & 28.49 & 0.821 & 0.274 \\
\midrule
Ours & 26.91 & 0.750 & 0.384 & 28.50 & 0.821 & 0.274 \\
\bottomrule
\end{tabular}
\end{table}

%% file: figures/X6_region_masks.tex
\begin{figure*}[t]
\centering
\includegraphics[width=\linewidth]{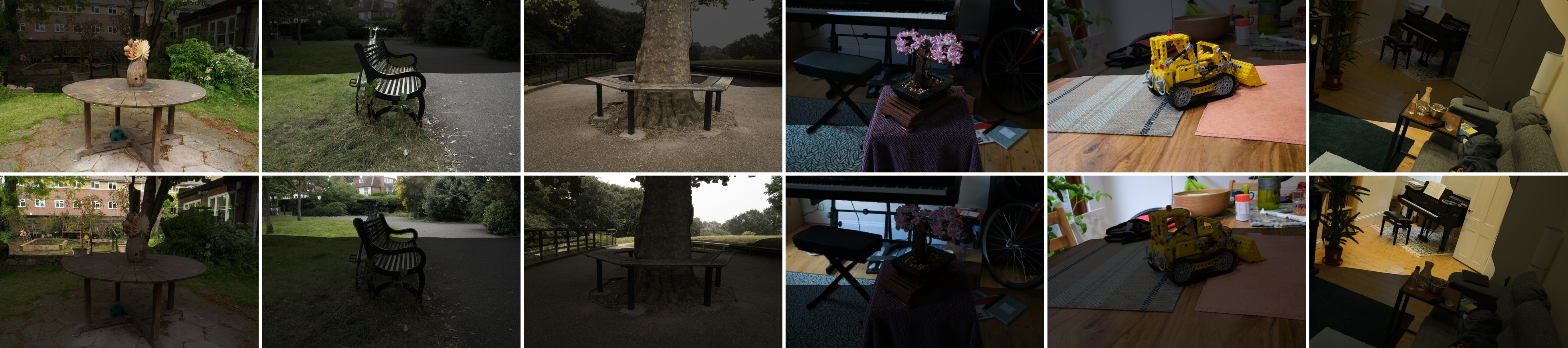}
\caption{%
Foreground and background masks. Following Hofer~\etal~\cite{hofer2026confidence}, we compute the region metrics of \cref{tab:benchmark} inside the foreground masks (top) and the background masks (bottom), shown for test views of \emph{garden}, \emph{bicycle}, \emph{treehill}, \emph{bonsai}, \emph{kitchen}, and \emph{room} with other content darkened. The band around the depth cut belongs to neither mask.
}\label{fig:region_masks}
\end{figure*}

%% file: tables/X5_convergence.tex
\begin{table}[t]
\caption{%
PSNR for training runs of 5k to 30k iterations on \emph{treehill}, \emph{garden}, and \emph{counter} at a budget of 1M Gaussians, averaged over two runs per scene. For fewer than 30k iterations, the training schedule (densification, relocation, and learning rate decay) is compressed by the same factor. The {\setlength{\fboxsep}{0pt}\colorbox{1st}{\strut\,best\,}} is color coded.
}\label{tab:convergence}
\centering
\setlength\tabcolsep{9.69pt}
\scriptsize
\begin{tabular}{lcccc}
\toprule
Method & 5k & 10k & 20k & 30k \\
\midrule
3DGS-MCMC~\cite{kheradmand243dgsmcmc}              & 25.60 & 26.21 & 26.61 & 26.79 \\
Hofer~\etal~\cite{hofer2026confidence} (our impl.) & 26.32 & 26.81 & 27.09 & 27.19 \\
Ours                                               & \cellcolor{1st}26.41 & \cellcolor{1st}26.89 & \cellcolor{1st}27.19 & \cellcolor{1st}27.29 \\
\bottomrule
\end{tabular}
\end{table}

%% file: tables/X6_per_scene_evil.tex
\begin{table*}[t]
\caption{%
Per-scene PSNR, SSIM, LPIPS, and training time (min) of the runs of \cref{tab:benchmark} on Mip-NeRF~360 and Zip-NeRF.
}\label{tab:per_scene_evil}
\centering
\setlength\tabcolsep{2.52pt}
\scriptsize
\begin{tabular}{lcccccccccccccccccccccccc}
\toprule
 & \multicolumn{6}{c}{PSNR$^\uparrow$} & \multicolumn{6}{c}{SSIM$^\uparrow$} & \multicolumn{6}{c}{LPIPS$^\downarrow$} & \multicolumn{6}{c}{Time$^\downarrow$} \\
\cmidrule(lr){2-7}\cmidrule(lr){8-13}\cmidrule(lr){14-19}\cmidrule(lr){20-25}
Scene & \rotatebox{90}{3DGS} & \rotatebox{90}{3DGS-MCMC} & \rotatebox{90}{ConeGS} & \rotatebox{90}{Hofer~\etal} & \rotatebox{90}{Ours w/o LR schedule} & \rotatebox{90}{Ours} & \rotatebox{90}{3DGS} & \rotatebox{90}{3DGS-MCMC} & \rotatebox{90}{ConeGS} & \rotatebox{90}{Hofer~\etal} & \rotatebox{90}{Ours w/o LR schedule} & \rotatebox{90}{Ours} & \rotatebox{90}{3DGS} & \rotatebox{90}{3DGS-MCMC} & \rotatebox{90}{ConeGS} & \rotatebox{90}{Hofer~\etal} & \rotatebox{90}{Ours w/o LR schedule} & \rotatebox{90}{Ours} & \rotatebox{90}{3DGS} & \rotatebox{90}{3DGS-MCMC} & \rotatebox{90}{ConeGS} & \rotatebox{90}{Hofer~\etal} & \rotatebox{90}{Ours w/o LR schedule} & \rotatebox{90}{Ours} \\
\midrule
\emph{bicycle}  & 25.74 & 26.24 & 25.63 & 26.11 & 26.09 & 26.18 & 0.770 & 0.799 & 0.771 & 0.796 & 0.795 & 0.798 & 0.227 & 0.189 & 0.191 & 0.175 & 0.175 & 0.171 & 4.7 & 5.7 & 10.1 & 7.9 & 10.0 & 10.3 \\
\emph{flowers}  & 21.77 & 22.21 & 21.41 & 21.83 & 22.08 & 22.10 & 0.606 & 0.643 & 0.625 & 0.644 & 0.649 & 0.651 & 0.360 & 0.318 & 0.295 & 0.286 & 0.289 & 0.287 & 3.2 & 3.8 & 7.2 & 5.1 & 8.0 & 8.2 \\
\emph{garden}   & 27.74 & 28.08 & 28.01 & 28.36 & 28.42 & 28.49 & 0.867 & 0.874 & 0.872 & 0.883 & 0.883 & 0.885 & 0.121 & 0.114 & 0.102 & 0.096 & 0.096 & 0.094 & 4.3 & 5.4 & 9.9 & 7.8 & 9.8 & 9.8 \\
\emph{stump}    & 26.98 & 27.75 & 26.87 & 27.59 & 27.56 & 27.57 & 0.773 & 0.809 & 0.777 & 0.803 & 0.803 & 0.805 & 0.247 & 0.202 & 0.217 & 0.198 & 0.198 & 0.195 & 4.0 & 4.6 & 8.5 & 6.2 & 8.2 & 8.6 \\
\emph{treehill} & 22.77 & 23.26 & 22.36 & 23.28 & 23.30 & 23.25 & 0.635 & 0.658 & 0.583 & 0.645 & 0.650 & 0.650 & 0.367 & 0.315 & 0.320 & 0.303 & 0.304 & 0.302 & 3.4 & 3.8 & 7.3 & 5.3 & 7.8 & 8.0 \\
\midrule
\emph{bonsai}   & 32.63 & 33.11 & 33.13 & 33.54 & 33.71 & 34.03 & 0.943 & 0.949 & 0.951 & 0.953 & 0.953 & 0.955 & 0.250 & 0.232 & 0.217 & 0.217 & 0.217 & 0.215 & 2.1 & 3.1 & 6.5 & 4.5 & 8.8 & 8.9 \\
\emph{counter}  & 29.32 & 29.64 & 29.46 & 30.02 & 30.18 & 30.28 & 0.910 & 0.919 & 0.915 & 0.924 & 0.923 & 0.925 & 0.254 & 0.232 & 0.224 & 0.216 & 0.217 & 0.215 & 2.3 & 3.3 & 6.8 & 4.9 & 9.6 & 9.5 \\
\emph{kitchen}  & 31.75 & 32.51 & 32.44 & 32.91 & 33.00 & 33.26 & 0.928 & 0.934 & 0.936 & 0.937 & 0.937 & 0.938 & 0.152 & 0.148 & 0.139 & 0.138 & 0.138 & 0.137 & 3.0 & 3.4 & 6.7 & 4.8 & 9.2 & 9.1 \\
\emph{room}     & 32.47 & 33.02 & 33.37 & 33.75 & 33.61 & 34.02 & 0.923 & 0.931 & 0.933 & 0.936 & 0.936 & 0.938 & 0.279 & 0.259 & 0.246 & 0.242 & 0.241 & 0.237 & 2.3 & 2.9 & 6.3 & 4.3 & 7.3 & 7.6 \\
\midrule
Mean            & 27.91 & 28.43 & 28.07 & 28.60 & 28.66 & 28.80 & 0.817 & 0.835 & 0.818 & 0.836 & 0.837 & 0.838 & 0.251 & 0.223 & 0.217 & 0.208 & 0.208 & 0.206 & 3.3 & 4.0 & 7.7 & 5.7 & 8.7 & 8.9 \\
\midrule
\emph{alameda}  & 23.16 & 22.64 & 23.34 & 23.75 & 23.77 & 24.22 & 0.732 & 0.734 & 0.748 & 0.760 & 0.762 & 0.768 & 0.451 & 0.445 & 0.416 & 0.405 & 0.402 & 0.399 & 2.3 & 3.2 & 5.9 & 4.9 & 8.6 & 8.7 \\
\emph{berlin}   & 26.68 & 26.51 & 27.11 & 27.03 & 27.03 & 27.40 & 0.887 & 0.888 & 0.898 & 0.898 & 0.899 & 0.903 & 0.400 & 0.393 & 0.377 & 0.374 & 0.371 & 0.368 & 3.3 & 4.2 & 7.5 & 7.0 & 10.8 & 10.9 \\
\emph{london}   & 25.82 & 25.83 & 26.59 & 26.42 & 26.38 & 26.58 & 0.806 & 0.820 & 0.835 & 0.836 & 0.836 & 0.840 & 0.437 & 0.407 & 0.381 & 0.383 & 0.382 & 0.380 & 2.0 & 3.1 & 5.9 & 4.9 & 8.3 & 8.4 \\
\emph{nyc}      & 26.75 & 26.82 & 27.98 & 27.58 & 27.66 & 28.00 & 0.838 & 0.838 & 0.857 & 0.851 & 0.852 & 0.857 & 0.384 & 0.376 & 0.345 & 0.353 & 0.350 & 0.346 & 2.3 & 3.1 & 5.9 & 4.7 & 7.5 & 7.6 \\
\midrule
Mean            & 25.61 & 25.45 & 26.25 & 26.19 & 26.21 & 26.55 & 0.816 & 0.820 & 0.834 & 0.836 & 0.837 & 0.842 & 0.418 & 0.405 & 0.380 & 0.379 & 0.376 & 0.373 & 2.5 & 3.4 & 6.3 & 5.4 & 8.8 & 8.9 \\
\bottomrule
\end{tabular}
\end{table*}

%% file: tables/X7_per_scene_ct.tex
\begin{table*}[t]
\caption{%
Per-scene results of the methods of \cref{tab:ct_synthetic} on the synthetic benchmark of R\textsuperscript{2}-Gaussian~\cite{zha2024r2gaussian} (3D PSNR and mean slice SSIM). The rows below the thin lines replace our default Gaussian falloff and are not color coded. The {\setlength{\fboxsep}{0pt}\colorbox{1st}{\strut\,best\,}} and {\setlength{\fboxsep}{0pt}\colorbox{2nd}{\strut\,second best\,}} are color coded.
}\label{tab:per_scene_ct}
\centering
\setlength\tabcolsep{5.45pt}
\scriptsize
\begin{tabular}{lcccccccccccccccc}
\toprule
Method & \rotatebox{90}{\emph{chest}} & \rotatebox{90}{\emph{foot}} & \rotatebox{90}{\emph{head}} & \rotatebox{90}{\emph{jaw}} & \rotatebox{90}{\emph{pancreas}} & \rotatebox{90}{\emph{beetle}} & \rotatebox{90}{\emph{bonsai}} & \rotatebox{90}{\emph{broccoli}} & \rotatebox{90}{\emph{kingsnake}} & \rotatebox{90}{\emph{pepper}} & \rotatebox{90}{\emph{backpack}} & \rotatebox{90}{\emph{engine}} & \rotatebox{90}{\emph{mount}} & \rotatebox{90}{\emph{present}} & \rotatebox{90}{\emph{teapot}} & \rotatebox{90}{Mean} \\
\midrule
\multicolumn{17}{l}{\emph{25 views, PSNR}} \\
NeAT~\cite{ruckert2022neat}                            & 31.64 & \cellcolor{1st}30.84 & 32.41 & 28.46 & 32.24 & 37.77 & \cellcolor{2nd}34.57 & \cellcolor{2nd}29.86 & 36.46 & 33.99 & 32.70 & 33.68 & \cellcolor{2nd}37.31 & 32.65 & 38.31 & 33.53 \\
R\textsuperscript{2}-Gaussian~\cite{zha2024r2gaussian} & \cellcolor{2nd}32.17 & 30.38 & 36.86 & 33.35 & 33.04 & 40.10 & 33.06 & 29.24 & \cellcolor{2nd}39.03 & \cellcolor{2nd}35.08 & \cellcolor{2nd}35.02 & 35.27 & \cellcolor{2nd}37.31 & \cellcolor{2nd}35.04 & 45.78 & 35.38 \\
Vol3DGS~\cite{talegaonkar2025vol3dgs}                  & 31.53 & 30.04 & 35.70 & 32.95 & \cellcolor{2nd}33.10 & 39.95 & 32.67 & 28.58 & 38.79 & 33.84 & \cellcolor{1st}35.20 & 34.28 & 36.26 & 35.01 & 45.80 & 34.91 \\
Exact-GS~\cite{yang2026exactgs}                        & 32.11 & 30.36 & \cellcolor{2nd}36.92 & 33.36 & 33.04 & \cellcolor{1st}40.14 & 33.07 & 29.26 & \cellcolor{2nd}39.03 & \cellcolor{2nd}35.08 & 34.97 & \cellcolor{2nd}35.30 & 37.25 & \cellcolor{1st}35.07 & 45.85 & \cellcolor{2nd}35.39 \\
FaCT-GS~\cite{pieta2026factgs}                         & 31.75 & 30.52 & 36.80 & \cellcolor{2nd}33.73 & 33.05 & 39.84 & 32.62 & 28.36 & 38.86 & 34.17 & 34.89 & 34.63 & 36.82 & 34.99 & \cellcolor{2nd}46.21 & 35.15 \\
Ours (Gaussian)                                        & \cellcolor{1st}33.29 & \cellcolor{2nd}30.79 & \cellcolor{1st}37.73 & \cellcolor{1st}34.56 & \cellcolor{1st}33.63 & \cellcolor{2nd}40.12 & \cellcolor{1st}34.71 & \cellcolor{1st}29.92 & \cellcolor{1st}39.10 & \cellcolor{1st}36.29 & 34.30 & \cellcolor{1st}36.96 & \cellcolor{1st}41.68 & 34.91 & \cellcolor{1st}46.55 & \cellcolor{1st}36.30 \\
\cmidrule{1-17}
Ours (Constant)                                        & 31.27 & 30.51 & 34.25 & 32.66 & 32.26 & 38.02 & 33.56 & 29.14 & 37.54 & 32.78 & 33.97 & 33.56 & 34.80 & 33.91 & 43.09 & 34.09 \\
Ours (Epanechnikov)                                    & 32.92 & 30.85 & 37.18 & 34.43 & 33.60 & 39.41 & 34.81 & 30.22 & 38.93 & 35.88 & 33.59 & 37.02 & 40.59 & 34.24 & 45.82 & 35.97 \\
\midrule
\multicolumn{17}{l}{\emph{25 views, SSIM}} \\
NeAT~\cite{ruckert2022neat}                            & 0.850 & \cellcolor{2nd}0.858 & 0.845 & 0.698 & 0.891 & 0.985 & 0.902 & \cellcolor{2nd}0.958 & 0.871 & 0.908 & 0.865 & 0.840 & 0.938 & 0.853 & 0.912 & 0.878 \\
R\textsuperscript{2}-Gaussian~\cite{zha2024r2gaussian} & \cellcolor{2nd}0.885 & 0.852 & 0.956 & 0.817 & 0.914 & \cellcolor{2nd}0.990 & \cellcolor{2nd}0.912 & 0.951 & \cellcolor{2nd}0.930 & 0.949 & \cellcolor{2nd}0.924 & 0.932 & 0.973 & 0.920 & 0.987 & 0.926 \\
Vol3DGS~\cite{talegaonkar2025vol3dgs}                  & 0.869 & 0.848 & 0.943 & 0.806 & 0.908 & \cellcolor{2nd}0.990 & 0.908 & 0.945 & 0.928 & 0.938 & \cellcolor{1st}0.925 & 0.919 & 0.965 & 0.919 & 0.987 & 0.920 \\
Exact-GS~\cite{yang2026exactgs}                        & 0.884 & 0.852 & 0.956 & 0.818 & 0.914 & \cellcolor{1st}0.991 & \cellcolor{1st}0.913 & 0.953 & \cellcolor{2nd}0.930 & 0.947 & \cellcolor{2nd}0.924 & 0.930 & 0.973 & 0.921 & \cellcolor{2nd}0.988 & 0.926 \\
FaCT-GS~\cite{pieta2026factgs}                         & 0.884 & 0.851 & \cellcolor{2nd}0.957 & \cellcolor{2nd}0.825 & \cellcolor{2nd}0.915 & \cellcolor{2nd}0.990 & 0.905 & 0.947 & 0.929 & \cellcolor{2nd}0.952 & 0.921 & \cellcolor{2nd}0.938 & \cellcolor{2nd}0.975 & \cellcolor{2nd}0.925 & \cellcolor{2nd}0.988 & \cellcolor{2nd}0.927 \\
Ours (Gaussian)                                        & \cellcolor{1st}0.899 & \cellcolor{1st}0.860 & \cellcolor{1st}0.965 & \cellcolor{1st}0.849 & \cellcolor{1st}0.922 & \cellcolor{1st}0.991 & 0.911 & \cellcolor{1st}0.962 & \cellcolor{1st}0.931 & \cellcolor{1st}0.965 & 0.914 & \cellcolor{1st}0.955 & \cellcolor{1st}0.984 & \cellcolor{1st}0.931 & \cellcolor{1st}0.990 & \cellcolor{1st}0.935 \\
\cmidrule{1-17}
Ours (Constant)                                        & 0.839 & 0.849 & 0.907 & 0.793 & 0.869 & 0.986 & 0.891 & 0.950 & 0.912 & 0.928 & 0.899 & 0.915 & 0.918 & 0.910 & 0.982 & 0.903 \\
Ours (Epanechnikov)                                    & 0.895 & 0.858 & 0.958 & 0.844 & 0.921 & 0.990 & 0.907 & 0.963 & 0.930 & 0.963 & 0.908 & 0.955 & 0.981 & 0.926 & 0.989 & 0.933 \\
\midrule
\multicolumn{17}{l}{\emph{50 views, PSNR}} \\
NeAT~\cite{ruckert2022neat}                            & 35.01 & \cellcolor{1st}32.20 & 35.03 & 29.55 & 35.25 & 38.81 & \cellcolor{1st}37.20 & \cellcolor{2nd}35.35 & 37.13 & 36.81 & 34.32 & 35.94 & 38.23 & 33.98 & 38.53 & 35.56 \\
R\textsuperscript{2}-Gaussian~\cite{zha2024r2gaussian} & \cellcolor{2nd}35.20 & 31.90 & \cellcolor{2nd}40.35 & 36.48 & 36.40 & 42.31 & 34.97 & 34.59 & \cellcolor{2nd}39.69 & 38.45 & 37.81 & 39.18 & \cellcolor{2nd}38.53 & 37.64 & 47.20 & 38.05 \\
Vol3DGS~\cite{talegaonkar2025vol3dgs}                  & 34.86 & 31.76 & 39.89 & 36.27 & 36.50 & \cellcolor{1st}42.39 & 34.74 & 34.14 & 39.68 & 38.06 & \cellcolor{1st}37.95 & 38.71 & 37.84 & \cellcolor{1st}37.73 & \cellcolor{1st}47.42 & 37.86 \\
Exact-GS~\cite{yang2026exactgs}                        & 35.18 & 31.90 & \cellcolor{1st}40.36 & \cellcolor{2nd}36.49 & 36.43 & \cellcolor{2nd}42.38 & 34.99 & 34.68 & \cellcolor{1st}39.70 & \cellcolor{2nd}38.47 & \cellcolor{2nd}37.90 & \cellcolor{2nd}39.22 & 38.41 & \cellcolor{2nd}37.70 & \cellcolor{2nd}47.40 & \cellcolor{2nd}38.08 \\
FaCT-GS~\cite{pieta2026factgs}                         & 34.61 & 31.66 & 40.22 & 36.27 & \cellcolor{2nd}36.65 & 42.27 & 34.45 & 33.57 & 39.63 & 37.84 & 37.35 & 39.03 & 38.39 & 37.36 & 47.31 & 37.78 \\
Ours (Gaussian)                                        & \cellcolor{1st}37.02 & \cellcolor{2nd}32.09 & 40.08 & \cellcolor{1st}36.78 & \cellcolor{1st}37.76 & 42.02 & \cellcolor{2nd}36.70 & \cellcolor{1st}35.49 & 39.36 & \cellcolor{1st}39.24 & 36.55 & \cellcolor{1st}40.59 & \cellcolor{1st}43.96 & 36.81 & \cellcolor{1st}47.42 & \cellcolor{1st}38.79 \\
\cmidrule{1-17}
Ours (Constant)                                        & 34.19 & 31.46 & 36.26 & 34.53 & 35.69 & 39.09 & 35.07 & 32.96 & 38.14 & 35.58 & 35.52 & 37.06 & 37.97 & 35.72 & 43.95 & 36.21 \\
Ours (Epanechnikov)                                    & 36.20 & 31.93 & 39.36 & 36.29 & 37.56 & 41.12 & 36.49 & 35.53 & 39.20 & 38.49 & 35.35 & 40.75 & 43.95 & 36.06 & 46.51 & 38.32 \\
\midrule
\multicolumn{17}{l}{\emph{50 views, SSIM}} \\
NeAT~\cite{ruckert2022neat}                            & 0.909 & \cellcolor{1st}0.881 & 0.887 & 0.740 & 0.931 & \cellcolor{2nd}0.988 & 0.927 & \cellcolor{2nd}0.983 & 0.879 & 0.922 & 0.896 & 0.850 & 0.946 & 0.876 & 0.912 & 0.902 \\
R\textsuperscript{2}-Gaussian~\cite{zha2024r2gaussian} & 0.935 & 0.877 & \cellcolor{1st}0.980 & 0.885 & \cellcolor{2nd}0.955 & \cellcolor{1st}0.994 & \cellcolor{2nd}0.939 & 0.979 & \cellcolor{2nd}0.936 & \cellcolor{2nd}0.972 & \cellcolor{2nd}0.955 & 0.966 & 0.982 & 0.951 & \cellcolor{2nd}0.990 & \cellcolor{2nd}0.953 \\
Vol3DGS~\cite{talegaonkar2025vol3dgs}                  & 0.931 & 0.876 & 0.977 & 0.881 & 0.953 & \cellcolor{1st}0.994 & 0.938 & 0.977 & \cellcolor{2nd}0.936 & 0.970 & \cellcolor{1st}0.956 & 0.963 & 0.981 & 0.951 & \cellcolor{2nd}0.990 & 0.952 \\
Exact-GS~\cite{yang2026exactgs}                        & \cellcolor{2nd}0.936 & \cellcolor{2nd}0.878 & \cellcolor{1st}0.980 & \cellcolor{2nd}0.886 & \cellcolor{2nd}0.955 & \cellcolor{1st}0.994 & \cellcolor{1st}0.941 & 0.981 & \cellcolor{1st}0.937 & \cellcolor{2nd}0.972 & \cellcolor{1st}0.956 & 0.966 & 0.983 & \cellcolor{2nd}0.952 & \cellcolor{1st}0.991 & \cellcolor{1st}0.954 \\
FaCT-GS~\cite{pieta2026factgs}                         & 0.929 & 0.872 & \cellcolor{2nd}0.979 & 0.878 & 0.953 & \cellcolor{1st}0.994 & 0.930 & 0.977 & 0.935 & \cellcolor{2nd}0.972 & 0.949 & \cellcolor{2nd}0.968 & \cellcolor{2nd}0.984 & 0.950 & \cellcolor{2nd}0.990 & 0.951 \\
Ours (Gaussian)                                        & \cellcolor{1st}0.940 & 0.877 & 0.978 & \cellcolor{1st}0.888 & \cellcolor{1st}0.957 & \cellcolor{1st}0.994 & 0.925 & \cellcolor{1st}0.986 & 0.933 & \cellcolor{1st}0.978 & 0.940 & \cellcolor{1st}0.972 & \cellcolor{1st}0.988 & \cellcolor{1st}0.953 & \cellcolor{1st}0.991 & \cellcolor{2nd}0.953 \\
\cmidrule{1-17}
Ours (Constant)                                        & 0.891 & 0.863 & 0.934 & 0.841 & 0.916 & 0.989 & 0.906 & 0.971 & 0.919 & 0.951 & 0.924 & 0.948 & 0.941 & 0.940 & 0.986 & 0.928 \\
Ours (Epanechnikov)                                    & 0.932 & 0.871 & 0.973 & 0.879 & 0.954 & 0.993 & 0.920 & 0.985 & 0.932 & 0.975 & 0.934 & 0.972 & 0.987 & 0.951 & 0.991 & 0.950 \\
\bottomrule
\end{tabular}
\end{table*}

%% file: tables/X8_per_scene_ct_real.tex
\begin{table*}[t]
\caption{%
Per-scene PSNR of the held-out projections on the real scans of NeAT~\cite{ruckert2022neat} (full resolution, NeAT's detector masks) for the methods and calibration groups of \cref{tab:ct_real}. On \emph{ceramic coral} with 25 projections, Exact-GS diverged at the default densification threshold, so that scan uses a threshold of $10^{-4}$ ($^\dagger$). The {\setlength{\fboxsep}{0pt}\colorbox{1st}{\strut\,best\,}} and {\setlength{\fboxsep}{0pt}\colorbox{2nd}{\strut\,second best\,}} are color coded.
}\label{tab:per_scene_ct_real}
\centering
\setlength\tabcolsep{6.55pt}
\scriptsize
\begin{tabular}{c@{\hspace{4pt}}lcccccccccccccc}
\toprule
 & & \multicolumn{7}{c}{Sparse view (25 projections)} & \multicolumn{7}{c}{Limited angle ($80^\circ$)} \\
\cmidrule(lr){3-9}\cmidrule(lr){10-16}
 & Method & \rotatebox{90}{\emph{ceramic coral}} & \rotatebox{90}{\emph{orange}} & \rotatebox{90}{\emph{pepper}} & \rotatebox{90}{\emph{pomegranate}} & \rotatebox{90}{\emph{teapot}} & \rotatebox{90}{\emph{textile flower}} & \rotatebox{90}{Mean} & \rotatebox{90}{\emph{ceramic coral}} & \rotatebox{90}{\emph{orange}} & \rotatebox{90}{\emph{pepper}} & \rotatebox{90}{\emph{pomegranate}} & \rotatebox{90}{\emph{teapot}} & \rotatebox{90}{\emph{textile flower}} & \rotatebox{90}{Mean} \\
\midrule
\multirow{3}{*}{\rotatebox[origin=c]{90}{\tiny\shortstack{Raw\\data}}} & R\textsuperscript{2}-Gaussian~\cite{zha2024r2gaussian} & 34.13 & \cellcolor{2nd}34.75 & 37.02 & 40.56 & 41.75 & 31.38 & 36.60 & 29.10 & 28.36 & 26.12 & 32.55 & 32.16 & 29.82 & 29.69 \\
 & FaCT-GS~\cite{pieta2026factgs}                         & 33.00 & 33.65 & 36.33 & 38.69 & 39.98 & 31.76 & 35.57 & 28.29 & 27.44 & 26.46 & 30.27 & 32.36 & 30.34 & 29.19 \\
 & Ours                                                   & 33.65 & 34.39 & 36.82 & 40.20 & 42.30 & 32.30 & 36.61 & 28.69 & \cellcolor{2nd}29.24 & 25.09 & 31.23 & \cellcolor{2nd}33.22 & 31.15 & 29.77 \\
\midrule
\multirow{3}{*}{\rotatebox[origin=c]{90}{\tiny\shortstack{Pose\\correction}}} & R\textsuperscript{2}-Gaussian~\cite{zha2024r2gaussian} & 34.12 & 34.73 & 38.85 & 41.05 & 41.99 & 31.81 & 37.09 & 28.29 & 28.36 & 25.96 & 29.02 & 32.18 & 30.44 & 29.04 \\
 & Exact-GS~\cite{yang2026exactgs}                        & 33.60$^\dagger$ & \cellcolor{1st}34.77 & 38.54 & 40.86 & 41.95 & 31.80 & 36.92 & 27.89 & 28.40 & 25.97 & 28.52 & 32.22 & 30.44 & 28.91 \\
 & Ours                                                   & 34.02 & 34.37 & \cellcolor{2nd}39.75 & 40.58 & 42.47 & \cellcolor{2nd}33.29 & 37.41 & 27.63 & \cellcolor{2nd}29.24 & 25.16 & 27.10 & 33.14 & \cellcolor{2nd}31.80 & 29.01 \\
\midrule
\multirow{2}{*}{\rotatebox[origin=c]{90}{\tiny\shortstack{Auto-\\calib.}}} & NeAT~\cite{ruckert2022neat}                            & \cellcolor{2nd}39.57 & 34.27 & 39.51 & \cellcolor{2nd}41.89 & \cellcolor{2nd}43.10 & \cellcolor{2nd}33.29 & \cellcolor{2nd}38.61 & \cellcolor{2nd}33.77 & \cellcolor{1st}31.06 & \cellcolor{2nd}27.59 & \cellcolor{1st}37.54 & 33.06 & 30.82 & \cellcolor{2nd}32.31 \\
 & Ours                                                   & \cellcolor{1st}41.92 & 34.67 & \cellcolor{1st}43.88 & \cellcolor{1st}42.02 & \cellcolor{1st}43.12 & \cellcolor{1st}33.52 & \cellcolor{1st}39.86 & \cellcolor{1st}36.39 & 28.96 & \cellcolor{1st}28.32 & \cellcolor{2nd}34.10 & \cellcolor{1st}33.81 & \cellcolor{1st}32.82 & \cellcolor{1st}32.40 \\
\bottomrule
\end{tabular}
\end{table*}